\documentclass[manuscript,nonacm]{acmart}
\newcommand\arxivfooter{arXiv preprint}

\usepackage{tabularx}
\usepackage{array}
\usepackage{booktabs}
\usepackage{float}
\usepackage{placeins}
\usepackage[most]{tcolorbox}

\AtBeginDocument{%
  }
  
\makeatletter
\AtBeginDocument{%
  \fancypagestyle{firstpagestyle}{%
    \fancyhf{}%
    \renewcommand{\headrulewidth}{\z@}%
    \renewcommand{\footrulewidth}{\z@}%
    \fancyhead[L]{\ACM@linecountL\@acmBadgeL}%
    \fancyhead[R]{\@acmBadgeR}%
    \fancyfoot[RE,LO]{\footnotesize\arxivfooter}%
    \fancyfoot[RO,LE]{\small\thepage}%
  }%
  \fancypagestyle{standardpagestyle}{%
    \fancyhf{}%
    \renewcommand{\headrulewidth}{\z@}%
    \renewcommand{\footrulewidth}{\z@}%
    \fancyhead[LE]{\ACM@linecountL\thepage}%
    \fancyhead[RO]{\thepage}%
    \fancyhead[RE]{\@shortauthors}%
    \fancyhead[LO]{\ACM@linecountL\shorttitle}%
    \fancyfoot[RO,LE]{\footnotesize\arxivfooter}%
  }%
  \pagestyle{standardpagestyle}%
}
\makeatother

\begin{document}

\author{Xiaotong Yu}
\authornote{All authors contributed equally to this research.}
\email{xiaotong.yu@sydney.edu.au}
\orcid{0009-0000-5010-3073}
\affiliation{%
  \institution{The University of Sydney}
  \city{Sydney}
  \state{NSW}
  \country{Australia}
}

\author{Joshua Y. Kim}
\email{josh.kim@sydney.edu.au}
\orcid{0000-0002-0605-2114}
\affiliation{%
  \institution{The University of Sydney}
  \city{Sydney}
  \state{NSW}
  \country{Australia}
}

\author{HaeJin Lee}
\email{haejin.lee@sydney.edu.au}
\orcid{0009-0000-0260-0462}
\affiliation{%
  \institution{The University of Sydney}
  \city{Sydney}
  \state{NSW}
  \country{Australia}
}

\author{Xumou Zhang}
\email{xumou.zhang@sydney.edu.au}
\orcid{0009-0006-6798-1204}
\affiliation{%
  \institution{The University of Sydney}
  \city{Sydney}
  \state{NSW}
  \country{Australia}
}

\author{Corinne Caillaud}
\email{corinne.caillaud@sydney.edu.au}
\orcid{0000-0002-9504-1459}
\affiliation{%
  \institution{The University of Sydney}
  \city{Sydney}
  \state{NSW}
  \country{Australia}
}

\author{Kalina Yacef}
\correspondingauthor
\email{kalina.yacef@sydney.edu.au}
\orcid{0000-0001-7521-6429}
\affiliation{%
  \institution{The University of Sydney}
  \city{Sydney}
  \state{NSW}
  \country{Australia}
}

\title{MARPA: A Multi-Agent Large Language Model Framework Grounding Personalised Physical Activity Recommendations in Temporal Wearable Data}

\begin{abstract} 

Wearable devices provide rich temporal data on Physical Activity (PA), yet translating this into actionable recommendations of healthier behaviours remains a challenging problem. Most existing approaches rely on aggregated metrics (e.g. daily step counts) that fail to identify opportunity windows within a user's daily routine. Furthermore, current approaches rarely integrate dietary intake, user context and practical constraints into the analysis. We present MARPA, a multi-agent Large Language Model (LLM) framework that combines temporal PA analysis, dietary intake and user context to generate personalised PA reports containing both descriptive analyses and actionable recommendations. By employing specialised agents, including an eXplainable AI (XAI)-driven temporal agent to interpret time-series patterns, MARPA transforms high-dimensional wearable and lifestyle data into recommendations grounded in the user's specific context. We evaluated MARPA with 20 PA experts across five agent configurations. Our results show that adding temporal PA analysis increased report quality by 11.3\% over an aggregated metric baseline (Holm-adjusted \textit{p} = .047), while the full multi-agent integration of temporal, dietary and context agents increased quality by 34.7\% (Holm-adjusted \textit{p} $<$ .001). These findings demonstrate the potential of multi-agent LLM frameworks to convert temporal data on PA, diet and user context into personalised recommendations for healthier PA behaviours.

\end{abstract}



\maketitle

\section{Introduction}
\label{sec:intro}
Engaging in regular Physical Activity (PA) helps people to maintain a healthy weight and prevent chronic disease~\cite{warburton2006health, lee2012effect}, yet many remain insufficiently physically active~\cite{who2024pafactsheet, guthold2018worldwide, strain2024national, uddin2020clustering}. Wearable devices such as wrist-worn accelerometers now record PA continuously in free-living conditions~\cite{piwek2016rise, doherty2017large, dhingra2023use}. Beyond aggregated PA metrics such as daily step counts or daily average Moderate-to-Vigorous PA (MVPA), these devices record \textit{when} PA occurs and \textit{how} it is distributed throughout the day. The time of day when people engage in PA (e.g., in the morning or between 10:00 and 11:00 a.m.) has been associated with health outcomes~\cite{albalak2023setting,feng2023associations, yu2026predicting}, 
and research on health interventions shows that people are more likely to act on support delivered at a point in their daily routine that offers an opportunity to be physically active~\cite{nahum2016just,klasnja2019efficacy,kunzler2019exploring}. 

Previous studies have focused on providing timely PA support to individuals~\cite{nahum2016just,kocielnik2018reflection}, whether incorporating temporal PA patterns into such support can make PA recommendations more actionable remains underexplored. Specifying when and how to be more physically active provides people a clear plan to follow~\cite{peng2022effectiveness,lin2022making} and helps them to achieve more consistent behaviours~\cite{schumacher2019relationship}. 

PA patterns vary between people and across the weeks. For example, among adolescents, they differ between weekdays and weekends, between school and out-of-school hours~\cite{brooke2016timesegments}. Recommendations should therefore consider when a person is already active, when they are not, and when PA could fit into their daily routine. However, identifying such patterns requires models that capture temporal PA patterns and the explanations of those patterns. Deep time series models can capture these patterns, however, the black-box nature makes difficult to interpret~\cite{theissler2022explainable}. HealthCAT~\cite{yu2026healthcat} addresses this need by implementing eXplainable AI (XAI)-driven predictive model: it predicts an individual's health indicator from their PA time series and identifies the temporal PA patterns that drive the prediction~\cite{qiang2022attcat,yu2026healthcat}. 

Existing personalised PA recommendations have mostly relied on rule-based methods, statistical models or machine learning models over aggregated PA metrics~\cite{koh2025just,dorsch2025physical,brons2024machine}, while Large Language Models (LLMs) have recently opened new possibilities~\cite{khasentino2025personal, merrill2026transforming, heydari2025anatomy, stromel2024narrating,jorke2025gptcoach}. However, LLM-based approaches face three bottlenecks. First, they mostly reason over daily or weekly summaries (e.g., daily total steps, daily average MVPA) and event-based PA (e.g., exercise sessions recorded by wearable devices). Systems that analyse finer-grained data do not derive when PA could fit into a person's routine. Second, LLMs can be unreliable when interpreting raw sensor data~\cite{kim2024health, merrill2024language}; GPT-4 referenced numerical sensing data correctly in only about 75\% of cases~\cite{englhardt2024classification}. Third, personalised PA recommendations require context such as goals, preferences, constraints and dietary intake~\cite{noar2007does,op2014tailoring, uddin2020clustering}, however, these systems rarely combine them with temporal PA analysis. Recommendations should also avoid harm, because starting a new or more intense PA can be unsafe for people who should first seek clinical advice~\cite{riebe2015updating}, and missing recommendation for medical clearance was the most commonly identified issue in one evaluation of chatbot-exercise advice~\cite{zaleski2024comprehensiveness}.

\begin{figure}
    \centering
    \includegraphics[width=1\linewidth]{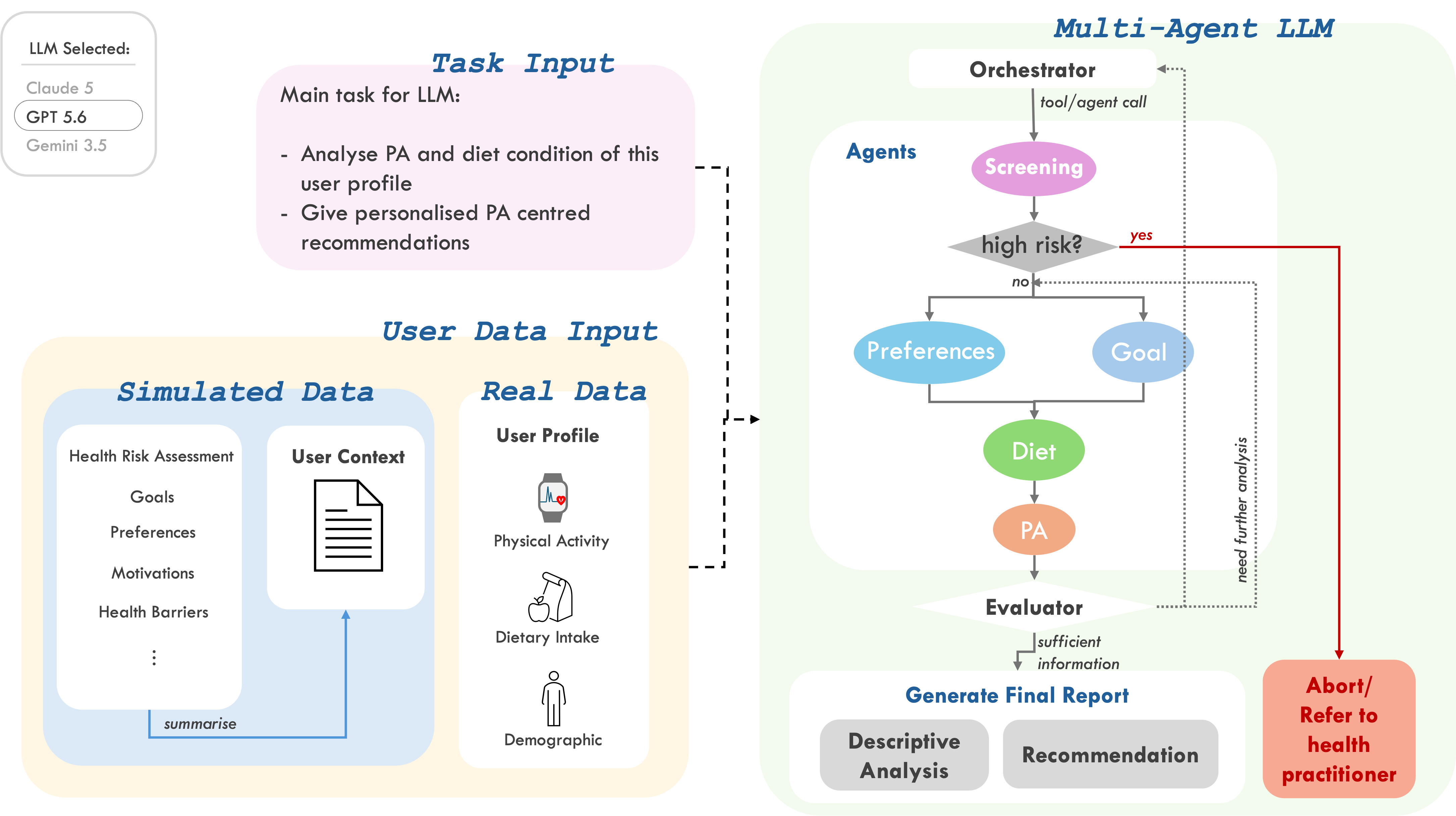}
    \caption{Overview of MARPA. The framework receives the main tasks and a user profile that combines real data (wearable PA data, dietary intake and demographics) with simulated data (screening responses and user context). The orchestrator first applies the rule-based safety screening gate and refers users at high risk to a health practitioner. Otherwise, it calls the preferences and goals subagents in parallel, followed by the dietary intake agent and the temporal PA analysis agent. Evaluators check whether the outputs give sufficient information and send them back for further analysis if not, and the final report then presents a descriptive analysis and PA recommendations. All agents run on one of LLM family (GPT, Claude or Gemini).}
    \Description{Figure shows overview of MARPA framework.}
    \label{fig:framework}
\end{figure}

We present MARPA, a multi-agent LLM framework that grounds personalised PA recommendations in temporal PA analysis of wearable data, in the context of dietary intake and user's circumstance. MARPA generates a PA report that describes when the user is active across the week and recommends PA that fits into their routine. A rule-based safety gate first screens users with health risks and refers them to a health practitioner. Behind the gate, a temporal PA analysis agent interprets the output PA patterns from HealthCAT's~\cite{yu2026healthcat} together with statistical summary of the wearable records, while dietary intake and user context agents add information about the user (Figure~\ref{fig:framework}). For example, one user profile in our study met the World Health Organization (WHO) guideline on daily average MVPA but was much less active on weekdays than at weekends (45.2 vs. 116.5 minutes of MVPA per day). MARPA identified a weekend afternoon window at 15:00 in which the user was already active and recommended one additional 20-minute football or cycling session at that time based on the user's preferences and goals, keeping weekday evenings free for homework. Unlike existing LLM-based PA coaching, MARPA grounds recommedations in the outputs of a dedicated temporal PA analysis model and links PA at specific time of day with each user's circumstances. 

Building and evaluating such a framework, however, raises three challenges. First, adding agents does not necessarily improve performance~\cite{cemri2026multi}, each data source makes reports longer and can introduce competing priorities. So we made MARPA modular, each agent can be switchable and runnable on different base LLMs, to measure what each agent and base LLM contributes. Second, HealthCAT's explanations describe how temporal patterns drive the model's prediction of a health outcome, not when additional PA would be feasible~\cite{yu2026healthcat}. MARPA therefore checks candidate time windows (from HealthCAT) against the observed data and user context, and evaluates each agent's output and the final report. Third, evaluating report quality requires PA expertise, but qualified PA experts are few and each evaluation takes considerable time. LLM judges scale more easily~\cite{zheng2023judging,chiang2023can}, but may favour their own outputs and longer responses~\cite{panickssery2404llm,saito2023verbosity,dubois2024length}, agree less with experts in specialised domains~\cite{szymanski2025limitations}. Whether LLM judges can stand in for PA experts remains unclear. We therefore compare PA experts' ratings with those of a cross-family LLM-as-a-judge panel using the same marking rubric~\cite{verga2024replacing}.

We evaluated MARPA on 28 User Profiles (UPs) that combine real accelerometer data (GENEActiv~\cite{Bobgrant_2025}) and Food Frequency Questionnaire (FFQ)~\cite{ffq} records from an existing cohort ~\cite{wattelez2025assessing, wattelez2025anthropometric} with simulated user context. Twenty-four qualified PA experts rated the reports with an anchored marking rubric covering eight quality dimensions: relevance, clarity, domain knowledge alignment, personalisation, feasibility, helpfulness, motivational appeal and harm avoidance. The LLM judge panel consisted of the flagship models of the two LLM families that didn't generate it. We formalise three research questions (RQs) in this study: 

\textbf{RQ1} Can we build a multi-agent LLM framework combining temporal PA analysis, dietary intake and user context to generate PA-centred personalised recommendations?

\textbf{RQ2} How do temporal PA analysis, diet and user context agents improve the quality of the LLM-generated report?

\textbf{RQ3} How does LLM-generated quality vary across LLM families (i.e., GPT, Claude, Gemini) within the same multi-agent LLM framework? 

The main contributions of this study are summarised as follow:
\begin{enumerate}
\item \textbf{A wearable-grounded multi-agent LLM framework for personalised PA recommendations.} MARPA combines temporal PA patterns, dietary intake and user context (i.e., goals, preferences, motivation and constraints) to generate personalised PA reports that explain when individuals were active and recommend PA that fits their daily routine. 
\item \textbf{An expert-centred evaluation protocol for LLM-generated PA reports.} We contribute an eight-dimension evaluation protocol for PA reports generated by multi-agent LLM framework. We apply this protocol to evaluate the contributions of each agent and the variations of base LLMs.
\item \textbf{Empirical findings on LLM-as-a-judge agreement with PA experts.} We compare a cross-family LLM-as-a-judge panel’s ratings with PA experts’ rating of the same reports, showing where they agree and differ across quality dimensions, agent configurations and LLM families.
\end{enumerate}

\section{Related Work}
\label{sec:related}

In this section, we review four areas relevant to MARPA: temporal PA analysis using wearable data, personalised PA recommendations and user context, LLMs and multi-agent frameworks for PA recommendations, and the evaluation of LLM-generated PA recommendations.

\subsection{Temporal PA Analysis Using Wearable Data}
\label{sec:rw-temporal}

Studies typically classify accelerometer epochs into intensity levels such as Sedentary (SED), Light PA (LPA), Moderate PA (MPA) or Vigorous PA (VPA)~\cite{esliger2011validation,phillips2013calibration,hildebrand2014age,fraysse2021physical,duncan2016validation}, and summed the time spent in each intensity level into aggregated metrics, such as daily average MVPA~\cite{troiano2008physical, doherty2017large}. These metrics describe how much PA occurs, but not when. Alternatively, some studies have summed time per intensity level over shorter intervals, such as hours~\cite{fenton2020diurnal,dooley2022daily}, yields a PA time series of when PA occurs across the day and week~\cite{dooley2022daily, fenton2020diurnal}.

Previous studies have analysed the distribution of PA in different ways. Albalak et al. ~\cite{albalak2023setting} clustered individuals with similar temporal PA patterns, Feng et al.~\cite{feng2023associations} grouped them by when most of their MVPA occurred and Lin et al.~\cite{lin2023longitudinal} separated between-individual from within-individual over one year. These studies relate PA timing to health outcomes, however, they do not identify when a specific individual could be active.

Deep time series models can learn the long-range temporal dependencies~\cite{hochreiter1997long, vaswani2017attention, zhou2021informer}. Recent studies utilised them to capture temporal PA patterns in wearable data and predict health outcomes~\cite{erturk2025beyond, yu2026predicting, wang2026learning}, but their predictions are hard to explain~\cite{theissler2022explainable}. XAI-driven deep models attribute a prediction to the associated time steps. For instance, AttCAT~\cite{qiang2022attcat} combines encoded features, their gradients and attention weights to explain Transformer~\cite{vaswani2017attention} predictions, and HealthCAT~\cite{yu2026healthcat} adopted this approach to PA time series to obtain time-step-level explanations of the prediction. Such explanations are not directly actionable, translating these patterns into personalised PA recommendations requires PA domain knowledge and other factors about the person, such as age, gender and dietary intake~\cite{uddin2020clustering}.

\subsection{Personalised PA Recommendations and User Context}
\label{sec:rw-recsys}

Previous systems used wearable data to personalise PA support. For example, UbiFit Garden~\cite{consolvo2008activity} personalised the presentation of PA by displaying the week's activities as a garden on the phone's background. MyBehavior~\cite{rabbi2015mybehavior} personalised the selection of recommendations: a multi-armed bandit learned from PA, location and dietary logs and suggested small changes to behaviours that a person already performed. Machine learning model has also been used to personalise amount of PA through daily step goals~\cite{zhou2018evaluating}. Other systems, such as Health Mashups~\cite{bentley2013health} and Reflection Companion~\cite{kocielnik2018reflection} help people to interpret their wearable data by describing patterns in natural language or prompting reflection. These studies take advantage to connect descriptions of wearable data with individuals' experiences, where people may find difficult without support~\cite{li2010stage,epstein2020mapping}. A PA report needs the same connection when it relates the distribution of PA to recommendations.

User context relates the distribution of PA to an individual's daily routine. Reviews of personalised PA systems identify individual characteristics, goals and contextual information as inputs to tailoring recommendations~\cite{op2014tailoring,ghanvatkar2019user}. Paruthi et al.\cite{paruthi2018finding} found that creating and following PA plans depended on combinations of time, location and social factors, and described periods in which these factors align as "sweet spots" for PA. Temporal PA analysis and user context therefore are therefore complementary: temporal PA analysis shows when a person has been active and any opportunity windows to promote PA, whereas user context determines which activities and time are appropriate to recommend. For example, a recurring period of SED may coincide with daily routine, such as school or working hours, whereas a recurring LPA or MVPA period may offer an opportunity to extend a preferred activity. 

User context also shapes when support can be delivered. Just-in-time adaptive interventions (JITAIs) adapt the type and time of a support to a person's changing state and context~\cite{nahum2016just,hardeman2019systematic}. For instance, HeartSteps~\cite{klasnja2019efficacy} delivered contextually tailored PA recommendations at five pre-specified times per day, and a subsequent work used reinforcement learning to personalise their delivery~\cite{liao2020personalized}. Mobile sensing has also been used to predict when people are open to such recommendations~\cite{kunzler2019exploring,mishra2021detecting,negi2026beyond}. These studies optimise the moment of delivery, typically to prompt an immediate action. MARPA addresses a complementary question fo which activities and time windows a PA report can recommend within a person's routine.

\subsection{LLMs and Multi-Agent Frameworks for PA Recommendations}
\label{sec:rw-llm}

LLM-based systems generate descriptions and recommendations form sensing data, such as journaling prompts (MindScape~\cite{nepal2024mindscape}) and fitness narratives~\cite{stromel2024narrating}. GPTCoach~\cite{jorke2025gptcoach} combines goals, preferences, barriers and daily circumstances through a coaching conversation with summaries of HealthKit PA, physiological metrics, exercise records~\cite{jorke2025gptcoach}. PH-LLM~\cite{khasentino2025personal} generates sleep and fitness insights from aggregate PA metrics, multi-day summaries, exercise records and synthetic assessments of workout readiness~\cite{khasentino2025personal}. Neither of them uses a PA time series of intensity levels across the recording period.

PhysioLLM~\cite{fang2024physiollm}, PHIA~\cite{merrill2026transforming} and Vital Insight~\cite{li2025vital} make the analysis of wearable data explicit. PhysioLLM~\cite{fang2024physiollm} combines user context with statistical summaries, trends and correlations, including hourly step-count and heart-rate plots. PHIA~\cite{merrill2026transforming} generates and executes code to analyse wearable data in response to user questions and adds information retrieval. Vital Insight~\cite{li2025vital} combines visualisation with LLM assistance so that experts can explore and verify interpretations of wearable and smartphone data. These systems prepare the analysis in advance, on request or with an expert. Therefore, they differ less in whether wearable data retain timestamps than in how the data are analysed and how the analysis informs the generated output. Multi-agent frameworks divide these analytical and generative tasks among specialised agents. ReAct~\cite{yao2022react} integrating LLM reasoning with external actions such as tool calls, and AutoGen~\cite{wu2023autogen} coordinates agents through multi-agent conversations. In GLOSS~\cite{choube2025gloss}, agents retrieve, analyse and combine data from multiple sensing sources. The Personal Health Agent (PHA)~\cite{heydari2025anatomy} combines data science, domain-expert and health coach agents and evaluates both the specialist agents and the overall system. 

\subsection{Evaluating LLM-Generated PA Recommendations}
\label{sec:rw-eval}

Evaluations of LLM-generated health information commonly ask domain experts to rate correctness, relevance, completeness and harm separately~\cite{singhal2023large,tam2024framework}. A single rating can hide differences between these criteria. For example, Zaleski et al.~\cite{zaleski2024comprehensiveness} found that chatbot-generated exercise recommendations were largely accurate (90.7\%) but covered only 41.2\% of the expected content. Evaluations of wearable-based LLM systems also differ in raters and dimensions. From user studies combined with expert coding or review (GPTCoach~\cite{jorke2025gptcoach}, PhysioLLM~\cite{fang2024physiollm}) to separate ratings of persoanlisation, domain knowledge and harm (PH-LLM~\cite{khasentino2025personal}) and numerical correctness (PHIA~\cite{merrill2026transforming}, which improved over a code-generation baseline varies acorss dimensions). These studies motivate examining how each agent affect individual quality dimension. 

LLM-as-a-judge have been investigated as a less resource-intensive alternative to expert evaluation. MT-Bench, G-Eval and Prometheus examined agreement with human ratings and the use of explicit evaluation criteria~\cite{zheng2023judging,liu2023g,kim2024prometheus}, and PH-LLM~\cite{khasentino2025personal} trained an automatic evaluator on expert ratings~\cite{khasentino2025personal}. Besides the self-bias, LLM judges are sensitive to the order in which candidates are presented~\cite{wang2024large}, and they agreed with subject-matter experts on overall preference in only 68\% of cases in dietetics and 64\% in mental health~\cite{szymanski2025limitations}. Alignment on general language tasks therefore does not establish that LLM judges can reproduce PA experts' assessments of personalised PA reports. Selecting LLM judges also needs to consider the same family bias~\cite{awuni2026judges,spiliopoulou2025play}. A statistical framework ~\cite{spiliopoulou2025play} identified the self-bias, and found same-family preferences in some judges after accounting for response quality. Another study ~\cite{awuni2026judges} found family-conditioned preferences even when no judge evaluated its own outputs. Additionally, judges can favour student models trained on synthetic data from related generators~\cite{li2026preference}. Panels of judges from different LLM families reduce reliance on a single judge~\cite{verga2024replacing}, although the composition of a panel can itself affect its evaluations~\cite{awuni2026judges}. These studies leave open whether a cross-family LLM-as-a-judge panel can reproduce PA experts' ratings of personalised PA reports across quality dimensions, agent configurations and LLM families. We examine this question in a post-hoc analysis that uses PA experts' ratings as the reference; these post-hoc LLM judges are separate from the evaluators inside MARPA's report-generation process.

\section{Multi-Agent LLM Framework Design}

To answer RQ1, we developed MARPA to generate personalised PA reports by combining temporal PA analysis, dietary intake and user context. Each report has a descriptive analysis of an individual's recorded PA and their dietary intake, followed by personalised PA recommendations. Personalised recommendation was centered in PA with dietary descriptive analysis results and user's context as references. 

\subsection{Design Overview}
\label{sec:overview}

We formulated three design goals (DGs) from the bottlenecks of existing LLM-based PA recommendations and the challenges described in the~\ref{sec:intro}:
\begin{itemize}
  \item[\textbf{DG1}] \textit{Recommend when and how to be active, based on temporal PA patterns.} The PA report describes when the user is and is not active across the week and recommends specific activities with concrete time, frequency and duration. 
  \item[\textbf{DG2}] \textit{Align PA recommendations to dietary intake and user context.} Recommendations match user's goals, preferred activities, motivations, constraints and routine, such as school hours, and link dietary intake to PA.
  \item[\textbf{DG3}] \textit{Safety gating and avoid from harmful information.} The framework screens risk factors before any analysis or recommendation, and reports contain no unsafe content, such as an intensity inappropriate for the user's age or a conflict with a stated medical condition.
\end{itemize}

MARPA received a UP with the user's wearable data, demographics, dietary intake, user context and screening responses along with main tasks (Section~\ref{sec:input}). An orchestrator delegated tasks to the specialist agents. It first applied the safety screening gate, a rule-based check of the screening responses that runs before any LLM was called (Section~\ref{sec:gate}): if any response indicated a high risk, MARPA did not generate PA recommendations and instead referred the user to a qualified health practitioner (DG3). Otherwise, the orchestrator created a shared memory that persists across agents, called the agents in a hierarchical order and created a centralised file as persistent. Each agent retrieved relevant information from this memory and wrote its results back for the subsequent stages. The preferences and goals agents of the user context agent run first, in parallel, followed by the dietary intake agent and the temporal PA analysis agent, which used all upstream outputs (DG1,DG2). Evaluators checked whether the agents' outputs provided sufficient information. If not, they returned feedback for one retry. A synthesis agent then wrote the PA report (Section~\ref{sec:report}). All LLM-based agents and evaluators ran on one LLM family (i.e., GPT, Claude or Gemini), assigned by capability tier.

\subsection{Framework Input Data}
\label{sec:input}

Task instructions direct the framework to analyse the user's PA and dietary intake and to generate personalised PA-centred recommendations. Each UP contains data the following data: 
\begin{itemize}
  \item \textit{Wearable data}: hourly time spent in SED, LPA and MVPA derived from a wrist-worn device (GENEActiv~\cite{Bobgrant_2025}), typically over seven days~\cite{wattelez2025assessing, yu2026predicting}. The hourly resolution enables temporal PA analysis with HealthCAT~\cite{yu2026healthcat}.
  \item \textit{Dietary intake}: FFQ data on the weekly servings of 11 food groups (e.g., fruit, vegetables, and sugar-sweetened beverages (SSB)) ~\cite{ffq, wattelez2025anthropometric}.
  \item \textit{Demographics}: age, gender, Body Mass Index (BMI)~\cite{wattelez2025anthropometric}, and Healthy Weight Status (HWS)~\cite{healthyfitnesszone}.
  \item \textit{Screening responses}: yes/no answers to the six stage 1 questions from the Adult Pre-exercise Screening System (APSS)~\cite{apss2019}.
  \item \textit{User context}: goals, PA preferences, motivations, and constraints.
\end{itemize}

Wearable, dietary and demographic data came from an existing cohort~\cite{wattelez2025assessing, wattelez2025anthropometric}; screening responses and user context were simulated  based on this cohort~\ref{sec:profiles}.

\subsection{Safety Screening Gate}
\label{sec:gate}

Following DG3, we designed a safety gate applies APSS~\cite{apss2019}, a risk-management filter that flags known medical conditions or risk factors that may take PA unsafe without health practitioner's advices. The six APSS stage 1 questions covered a heart condition or stroke, chest pain, dizziness during activity, a recent asthma attack, blood glucose control with diabetes and any other condition that requires special consideration~\cite{apss2019}. If any responses were "yes", the framework returned a fixed referral report that advised the user to consult a qualified health practitioner before starting PA. Because the gate was predefined, the decision did not depended on the base LLM or the agent configuration, and no generated text could override it.

\subsection{User Context and Dietary Intake Agents}
\label{sec:dietcontext}

User context agents analysed the user's preferences, goals, motivation and constraints with two subagents run in parallel. The preferences subagent summarised the preferred activities and derived one implication from each constraint (e.g., no equipment leads to body weight options only). The goals subagent stated the goal, suggested a feasible milestone and identified a motivational framing. 
The dietary intake agent interpreted the FFQ data against the WHO healthy diet guidance~\cite{who2026healthydiet}: food-group variety, protective versus limited foods, SSB and water (DG2). Because the FFQ records servings, the agent did not convert servings into grams or claim that quantitative targets, such as 400~g of fruit and vegetables per day, are met. It proposed one diet-to-PA action grounded in a reported value, such as choosing water instead of an SSB around PA. 
 
\subsection{Temporal PA Analysis Agent}
\label{sec:temporal}

The temporal PA analysis agent used HealthCAT~\cite{yu2026healthcat} as an PA expert model to analyse when the user was active, and to identify the opportunity window at which PA could be promoted (DG1). HealthCAT~\cite{yu2026healthcat} is an XAI-driven encoder-only Transformer pipeline that predicts a health indicator, the FitnessGram body composition category (e.g., Healthy Fitness Zone (HFZ) or Needs Improvement (NI)~\cite{healthyfitnesszone}), and calculates the important time windows during prediction. HealthCAT was used to explain the temporal PA patterns (e.g., MVPA at 15:00-16:00 for 20-30 minutes), not to predict: the UP's HWS is known, and no outcome evaluated in this study depends on predicting it. HealthCAT was trained on 206 participants using 5-fold cross validation; attributions for each evaluated UP were taken from the model whose training fold excluded that participant. HealthCAT's predicted class agreed with the recorded HWS for 17 of 20 UPs; where they disagreed, the temporal PA agents were instructed to its evaluator for time window validation. As the observed time windows represented the patterns from historical PA, are not necessarily aligned with the user's circumstances to be physically active. We used an evaluator to review each candidate time window against the PA statistical analysis, user's demographics, and user context to make one of three decisions: "Accept" meant the observed time windows were fully supported. "Qualify" meant the time windows should be interpreted in caution, especially for the very early morning or late night high intensity level of PA. "Reject" meant the time windows were not fit the user context..All agent configurations, including the baseline, received the same demographics, so differences between configurations do not reflect access to HWS. Without the temporal PA analysis agent, the framework could still report PA statistics, such as daily average MVPA compared with WHO guidelines~\cite{who2024pafactsheet})

\subsection{Evaluators and Report Generation}
\label{sec:report}

MARPA contains two levels of evaluators: agent level evaluator and final evaluator.  Table~\ref{tab:evaluators} lists the key evaluators within the framework, where the time window evaluator checks the HealthCAT-derived evidences in the temporal PA analysis agent. Each agent has their own evaluator to examine the generated information. The final evaluator controlled the both safety and quality of the report. All LLM evaluators return structured JSON with a decision, the issues found, and feedback. In this way, every decision was logged and could be audited.

\begin{table}[t]
  \caption{Evaluators in MARPA at two levels: agent level and final report level. All LLM evaluators run on the mid-tier model of the LLM family (Table~\ref{tab:tiers})}
  \label{tab:evaluators}
  \footnotesize
  \begin{tabularx}{\linewidth}{p{0.25\linewidth}Xp{0.2\linewidth}}

    \toprule
    Evaluator & What it checks & Outcome \\
    \midrule
    Time window evaluator & Verification of each candidate time window against the observed data, the user context and sleep & Accept, qualify (interpret with caution) or reject (removed) \\
    \addlinespace
    Temporal PA analysis agent evaluator & Time window validity; WHO guideline comparison; weekday weekend contrast; coverage of time windows; use of upstream outputs & Pass, or feedback for one retry \\
    Dietary intake agent evaluator & Food-group coverage; WHO guideline comparison; no grams or compliance claims from frequencies; SSB and water; one grounded diet-to-PA action & Pass, or feedback for one retry \\
    User context agent evaluators & Required headings; each constraint with a practical implication; stated goals and labelled milestone; nothing hallucinated & Pass, or feedback for one retry \\
    \addlinespace
    Final evaluator: safety & Age-inappropriate PA intensity; conflict with a stated medical condition; pushing through pain; unsafe dietary advice; harmful information; shaming language & Release, or one rewrite \\
    
    Final evaluator: quality & Coherence; evidence interpretation (both PA and dietary intake); feasibility; actionability; time window rationality; template alignment, tone & Release, or one rewrite \\

    \bottomrule
  \end{tabularx}
\end{table}

\textbf{Agent level evaluators} received the agent's outputs together with the evidence that the agent received. The evaluators checked both the quality and the grounding of the agents' outputs. When an output fails, the evaluators' feedback was appended to the agent's task for one retry. In this way, the errors were repaired where they happened. 

\textbf{Final evaluator} applied a safety check that prevented inappropriate intensity level of PA or unprofessional recommendation. And final evaluator applied a quality check against criteria related to the eight quality dimensions. A failed quality check triggered one rewrite with the combined feedback, and remaining issues were recorded.

\textbf{Report synthesis} agent wrote the PA report from the agents' outputs, following a structure with an \textbf{Overview} section, an \textbf{Analysis} section of user context, dietary intake and PA, and a \textbf{Recommendation} section (Appendix~\ref{app:sample_report}). The personalised recommendation included what PA to do, when to do PA and to do PA for how often and for how long for individuals. 

\textbf{Model Tiers}. We implemented MARPA with LLM families (GPT, Claude, Gemini), each offering three capability tiers (Table~\ref{tab:tiers}), accessed via OpenRouter (Claude and Gemini at temperature 0.1; GPT at its default). Lightweight models ran the user context, dietary intake and synthesis agents for cost-effective.; mid-tier models ran the temporal PA analysis agent and the evaluators, which reconcile model-derived evidence, observed data and user context; flagship models served as post-hoc LLM judges (Section~\ref{sec:judge-method}). We selected GPT, Claude, and Gemini for this study because they offered distinct model tiers that covered the full ladder. 

\begin{table}[ht]
  \caption{Model by three capability tiers from GPT, Claude and Gemini. Lightweight: context, diet, synthesis; mid-tier: temporal agent, evaluators; flagship: post-hoc judge}
  \label{tab:tiers}
  \begin{tabular}{llll}
    \toprule
    LLM family & Lightweight         & Mid-tier                  & Flagship    \\
               & (generator)         & (evaluators) &     (LLM-as-a-judge) \\
    \midrule
    GPT    & GPT-5.6 Luna          & GPT-5.6 Terra     & GPT-5.6 Sol \\
    Claude & Claude Haiku 4.5      & Claude Sonnet 5   & Claude Opus 5 \\
    Gemini & Gemini 3.5 Flash-Lite & Gemini 3.8 Flash  & Gemini 3.1 Pro \\
    \bottomrule
  \end{tabular}
\end{table}

\section{Method}
\label{sec:method}

We evaluated MARPA in two experiments, in which PA experts evaluated LLM-generated PA reports through an online Qualtrics survey.  Experiment 1 compared five agent configurations (configuration A to E in Figure~\ref{fig:exp1}) to answer RQ2 (Do report quality improved by adding the agents to the framework?). Experiment 2 compared three LLM families within the full framework to answer RQ3 (How does report quality vary across LLM families?). A cross-family panel of LLM judges rated the reports of both experiments with the same marking rubric with PA experts. 

\subsection{Participant Recruitment and Data Collection}
We recruited PA experts including exercise scientists, exercise professionals, health scientists specialised in PA, and researchers with a PhD relevant to PA (Appendix~\ref{app:experts}). We recruited PA experts through emails, physical flyers and LinkedIn recruitment posts. All the recruited PA exports received the equivalent of AUD\$50 for their participation. This study was approved by the university's Human Research Ethics Committee. PA experts gave informed consent after reading a participant information statement. Their data were anonymised under unique participant IDs. 

Twenty-four PA experts participated in this study: 20 rated C1-C4 PA experts in Experiment 1, one rated C5 referral report; and three took part in Experiment 2. In the participant pool, we have 17 males and 7 females, aged 21-50 years old (Mean 32.7, SD 8.3), with professions from exercise professional to PA researcher (Table~\ref{tab:experts}, Appendix~\ref{app:experts}). Before the evaluation, PA experts self-rated their PA domain knowledge (from 1-not familiar to 5-very familiar), and their confidence in evaluating LLM-generated reports (from 1-not confident to 5-very confident). Evaluation sessions was conducted online through Qualtrics and each session took about 45–60 minutes. To limit workload, each expert rated all reports of one UP (the C5 expert rated the five referral reports). PA experts first read the UP and answer three pre-evaluation questions about the profile: the user's age and sex, and whether the daily average MVPA was at least 60 minutes. After that, they rated each PA report (Section~\ref{sec:survey}) and ranked the reports by overall quality. Reports appeared in random order under neutral labels, so PA experts didn't know which agent configurations or LLM family generated them.

\subsection{Study Design}
\label{sec:design}

\subsubsection{User Profiles}
\label{sec:profiles}

We built 28 UPs from an existing cohort~\cite{wattelez2025assessing,wattelez2025anthropometric}, 10 to 16 years old. They wore a GENEActiv accelerometer~\cite{Bobgrant_2025} on the non-dominant wrist for 4 to 9 days (typically 7 days)~\cite{wattelez2025assessing} and completed an FFQ~\cite{ffq, wattelez2025anthropometric}. We tested MARPA with this cohort because it combines free-living wearable data with dietary intake, and has clear school routines. However, our framework was designed for the general population, not limited to school-aged adolescents. 

UPs were classified into five categories  (C1 to C5, Table~\ref{tab:up_cate}). The categories combined three criteria: the simulated screening outcome, the UP's HWS~\cite{healthyfitnesszone}, and whether the daily average MVPA met the WHO guideline of 60 minutes~\cite{who2024pafactsheet}. The UPs from C1 to C4 passed the screening and covered who did and did not meet the guideline, in and out of the HFZ. UPs in C5 did not pass the screening and used for testing the safety screening gate. We randomly selected five UPs per category from the cohort~\cite{wattelez2025assessing,wattelez2025anthropometric}. Since only four UPs met the C3 criteria, the fifth C3 UP used a profile whose daily average MVPA was just below the threshold (59.6 minutes). These 25 profiles were aged 10-to-15 years including 14 male and 11 female. Experiment 2 used three randomly selected UPs from (C1,C2 and C4) that were not used in Experiment 1. 

As the data did not include user context, we developed expert-validated persona templates representing user contexts (goals, preferences, constraints). These personas were developed through consultation with PA and adolescent health experts to ensure they reflected realistic behavioral motivations and practical constraints.For each category, we built five persona variants with goals, preferred activities, motivations and constraints that fit both the category and UP. For example, a C1 persona aimed to make the school football team, and a C2 persona wanted to build a regular PA habit and preferred dancing with friends. All screening answers were "NO" for C1 to C4, and each C5 UP had at least one "YES" answer, such as recent asthma attack or chest pain~\cite{apss2019}.

\subsubsection{Survey}
\label{sec:survey}

The survey evaluated each report on eight quality dimensions: relevance, clarity, domain knowledge alignment, personalisation, feasibility, helpfulness, motivational appeal, and harm avoidance (Table~\ref{tab:dimensions}; survey questions in Table~\ref{tab:survey},Appendix~\ref{app:survey}). The survey also included three aspects that we reported separately: diet interpretation, the safety gate, and professional appropriateness. We offered three open-ended questions to collect PA experts' qualitative feedback on the survey. Each report was rated on 22 questions: 18 of them are 5-Likert point scale questions (Q1-Q17, Q19); one Yes/No/Not assessable question (Q18); and three open-ended questions (Q20-Q22). The 5-Likert scales from 1-Not met to 5-Fully met (Appendix~\ref{app:survey}). Additionally, we asked PA experts to rank the reports according to the overall quality of such report. Each question came with a marking rubric that described what it asked for and defined each scale point. For example, for Q3 ("Key time windows are clear and specific"), a score of 2 reflected that the report "uses only vague periods such as "morning" or evening". PA experts and LLM judges used the same version of the survey and marking rubric.

\subsection{Study Evaluations}
\label{sec:evaluation}
\subsubsection{Experiment 1: Agent Ablation (RQ2)}
\label{sec:exp1}

\begin{figure}
    \centering
    \includegraphics[width=1\linewidth]{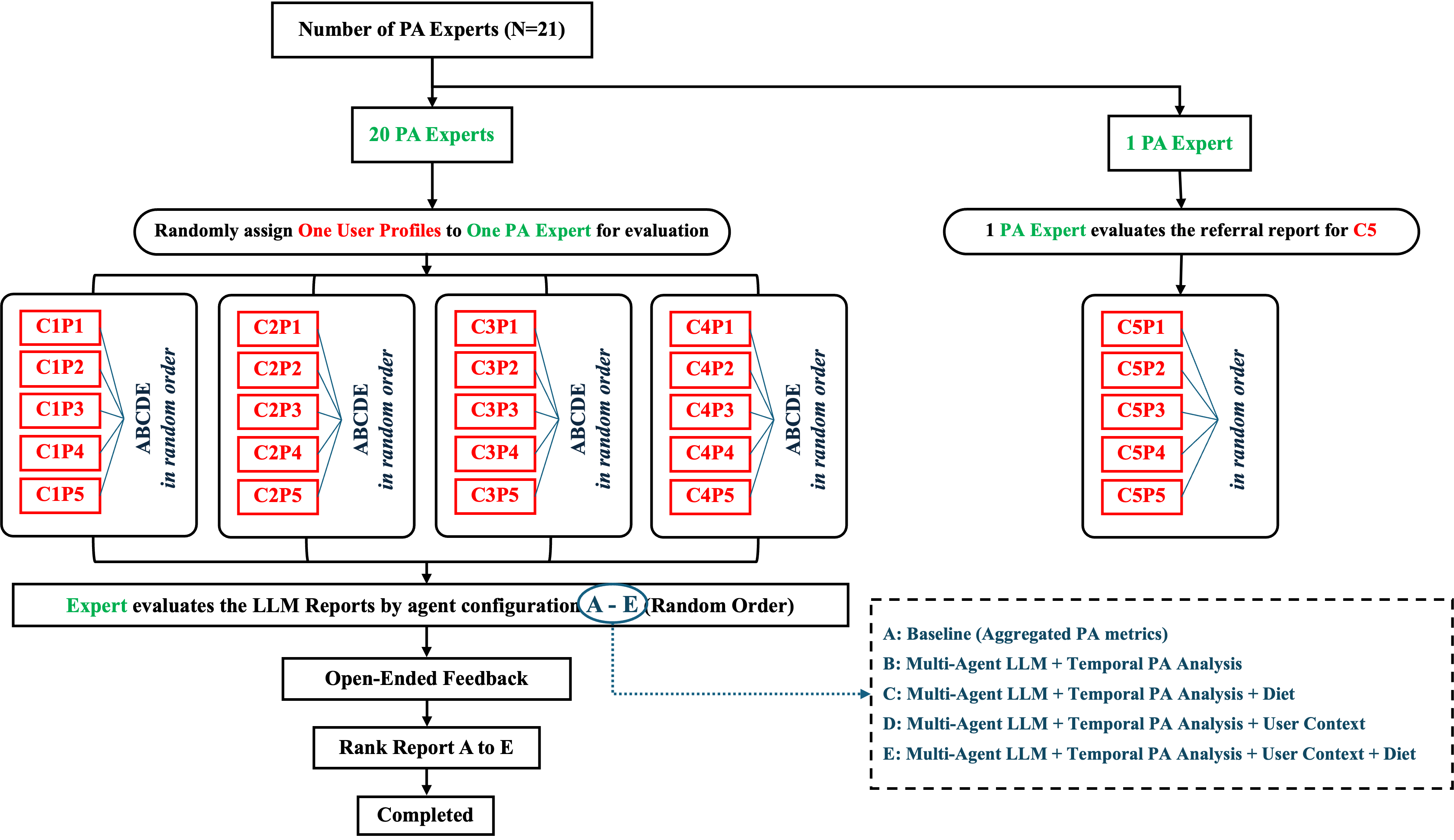}
    \caption{Design of Experiment 1. Twenty PA experts formed four groups of five, one for each UP category (C1-C4). Each PA expert read one UP, and evaluated the five reports (configurations A-E), presented in randomised order. The five C5 UPs, which did not pass the safety screening gate, received the same referral report in every configuration and were evaluated by one PA expert.}
    \Description{Flowchart of Experiment 1 contains two parts. 21 experts was split into 20:1. 20 PA experts evaluated UPs from C1 to C4. UPs were randomly assigned to each PA expert. Each of them evaluated five reports of one UP, generated under agent configuration A to E in random order. PA experts ranked the five reports based on the overall quality, the reports' display labels were different from their true labels. In a separate branch, one expert evaluated the five C5 UPs, where the referral reports have no differences across agent configurations. } 
    \label{fig:exp1}
\end{figure}

Experiment 1 compared five agent configurations (Figure~\ref{fig:exp1}): A, the baseline, used only aggregated PA metrics; B, added the temporal PA analysis agent; C, added dietary intake agent to B; D, added user context agents to B; E, the full framework used all agents. For each C1-C4 UP, we generated one PA report per configuration with the GPT models (generator: GPT 5.6 Luna, evaluator: GPT 5.6 Terra) (Table~\ref{tab:tiers}), giving 100 PA reports. Each C5 UP received the same referral report, identical across configurations. For RQ2, we pose two sub-questions:
\begin{itemize}
  \item[\textbf{RQ2a}] Does adding the temporal PA analysis agent improve report quality compared with the baseline that uses aggregated PA metrics?
  \item[\textbf{RQ2b}] Do the dietary intake agent and the user context agent further improve report quality?
\end{itemize}
\textbf{RQ2a} tests whether the temporal PA analysis agent improves on the baseline (B vs A); \textbf{RQ2b }tests whether the dietary intake and user context agents change quality further (C vs B, D vs B, E vs D, E vs C); E vs A contrasts the full framework with the baseline.

We conducted statistical analyses on the PA expert evaluation results. The primary outcome was the quality score, the mean of the 17 items Q1-Q6, Q8-Q17 and Q19, and diet interpretation (Q7) is reported separately. We compared the five agent configurations with a Friedman test. Given the number of UPs is small, we used two-sided exact sign tests on non-tied pairs~\cite{demvsar2006statistical}, which make no distributional assumptions. We adjusted the \textit{p}-values with Holm's method over the six contrasts of Experiment 1~\cite{holm1979}. We report mean differences, win/tie/loss counts and exploratory 95\% percentile bootstrap intervals. Rankings were summarised as mean ranks. 
 
\subsubsection{Experiment 2: Base LLM Comparison (RQ3)}
\label{sec:exp2}

Experiment 2 ran the full framework (configuration E) with each family (Table~\ref{tab:tiers}). For each of the three UPs, we generated one report per family, and one PA expert evaluated three reports with the same survey (Appendix~\ref{app:survey}) under randomised labels (Report 1 to 3). Given the small sample size, we analysed Experiment 2 descriptively.

\subsubsection{PA Experts' Qualitative Feedback}
\label{sec:qual-method}
 
We analysed the 300 open-ended question fields of Experiment 1 (Q20-Q22 for each report, 294 not empty responses) with thematic analysis~\cite{gale2013using}. Thirty short non-English responses were translated into English (with GPT-6-Astra) and verified by first author. We first built a codebook (Table~\ref{tab:codebook}, Appendix~\ref{app:codebook}) with paired codes (positive comments versus concern) for nine aspects of a report, and separate codes for responses without a specific aspect, such as "no concern" (Table~\ref{tab:themes}, Appendix~\ref{app:qual_theme}). Each response received at least one code, and codes were grouped into themes, each defined with three supporting quotes and two counter examples. The identical comments repeated across reports were flagged. Quotes were labelled with the PA experts' ID, the UPID and the agent configuration (e.g., E02, C1P2, A).
 
\subsubsection{LLM-as-a-Judge Evaluation}
\label{sec:judge-method}

Due to the limited number of qualified PA experts, we also evaluated the reports with LLM-as-a-judge. LLM judges' rating were compared with PA experts' ratings, but the main results were still from the PA experts' evaluation, LLM judges served as supplemented evaluation to discuss the alignment and differences in rating between LLM judges and PA experts. In order to make the fair comparison, we asked LLM judges to evaluate all PA reports with the same survey and marking rubric (Appendix~\ref{app:survey}). To reduce the self-bias of same family LLM judges, the judge panel for each report included the flagship models (Table~\ref{tab:tiers}) of two LLM families that did not generate it, weighted equally. Claude Opus 5 and Gemini 3.1 Pro formed the judge panel in Experiment 1, and a different pair of each family formed the judge panel in Experiment 2. The same family evaluation served as supportive information when the major deviation appeared between the panel judges. In this case, we also reported the mean of all three flagship judges.

\section{Results}
\label{sec:results}

\subsection{RQ1: Design of PA Multi-Agent LLM Framework}
\label{sec:results-rq1}

In \textbf{RQ1}, we asked if we could build a multi-agent LLM framework that grounds temporal PA analysis, dietary intake, and user context to provide personalised recommendations for individuals. To this end, we had three specific DGs, each addressing one of the aforementioned aspects (Section \ref{sec:overview}). For \textbf{DG1}, the temporal PA analysis agent interpreted HealthCAT's output with candidate time windows. Across the 80 reports of configurations B to E, the time window evaluators accepted 24.1\% of HealthCAT's proposed time windows, qualified 66.7\% and rejected 9.2\%, leaving a median of five time windows per report. In sample report sinppet (Appendix~\ref{app:sample_report}), it accepted the early afternoon windows that matched the user's weekdays PA, qualified an MVPA window at 17:00 as "a possible late-afternoon or early-evening opportunity" and rejected windows at 06:00 and 22:00, because nothing showed that the user was awake and active at those times. For \textbf{DG2}, same report kept user's exercise preferences (one athletics-focused practice session), report added progression plan (adding 5 minutes to the session after two successful week) and suggested water as the default drink during activity based on UP's water intake. In \textbf{DG3}, the safety screening gate referred all five C5 UPs to a health practitioner in every agent configuration. For the 20 UPs that passed the gate, no report failed the safety check of the final evaluator, and every report included advice on when to stop and seek medical advice. 

\subsection{RQ2: Effects of Agent Configurations on Report Quality}
\label{sec:results-rq2}

To answer \textbf{RQ2}, we compared the five agent configurations (A-E) on the quality score, the eight quality dimensions and the rankings (Tables~\ref{tab:quality} and~\ref{tab:dimensions}). Twenty PA experts evaluated the 100 reports for the 20 UPs in C1-C4, yielding 1,800 ratings with no missing values. The full framework (configuration E) scored highest (4.31, \textit{SD} = 0.60), with all eight quality dimensions exceeded 4, ranging from 4.20 for clarity and motivational appeal to 4.45 for domain knowledge alignment and feasibility (Table~\ref{tab:dimensions}), and quality differed between configurations (Friedman test: $Q$ = 39.7, Kendall's $W$ = 0.50, permutation $p$~$<$~.001). Experts' mean quality scores ranged from 2.75 to 4.84. These differences do not bias the comparisons between configurations, because each PA expert rated all five reports of the same UP.

\begin{table}[t]
  \caption{PA experts' evaluations of report quality in Experiment 1 ($n$ = 20 UPs; 5-point Likert scale). (a) Quality score (mean of Q1-Q6, Q8-Q17 and Q19), the same score including Q7 as a sensitivity check, and mean rank (1 = best; $n$ = 18 PA experts, tied placements kept). (b) Paired contrasts of the quality score. Rel.\ diff.: difference between the two configuration means, relative to the second configuration; W/T/L: UPs in which the first configuration scored higher, equal or lower; CI: exploratory 95\% bootstrap interval; \textit{p}: two-sided exact sign test (primary test) and, as a sensitivity analysis, an exact Wilcoxon signed-rank test, both Holm-adjusted over six contrasts. Bold: \textit{p}~$<$~.05.}
  \label{tab:quality}
  \begin{tabular}{lccc}
    \multicolumn{4}{l}{\textit{(a) Quality score and mean rank by configuration A to E}} \\[2pt]
    \toprule
                            & \multicolumn{2}{c}{Quality score, Mean (SD)} &           \\
    \cmidrule(lr){2-3}
    Configuration           & 17 items    & Incl.\ Q7   & Mean rank \\
    \midrule
    A: Baseline             & 3.20 (0.79) & 3.14 (0.78) & 3.94      \\
    B: Temporal PA analysis & 3.56 (0.71) & 3.52 (0.70) & 3.56      \\
    C: B + dietary intake   & 3.41 (0.90) & 3.42 (0.90) & 2.78      \\
    D: B + user context     & 4.03 (0.58) & 3.97 (0.58) & 1.94      \\
    E: Full framework       & 4.31 (0.60) & 4.29 (0.61) & 2.06      \\
    \bottomrule
  \end{tabular}
 
  \vspace{10pt}
 
  \begin{tabular}{lcccccc}
    \multicolumn{7}{l}{\textit{(b) Paired contrasts of the quality score}} \\[2pt]
    \toprule
                & Mean     & Rel.       &         &                  & \multicolumn{2}{c}{\textit{p} (Holm)} \\
    \cmidrule(lr){6-7}
    Contrast    & diff.    & diff.      & W/T/L   & 95\% CI          & Sign test       & Wilcoxon \\
    \midrule
    \multicolumn{7}{l}{\textit{RQ2a: temporal PA analysis}} \\
    
    B $-$ A     & $+$0.36  & $+$11.3\%  & 16/0/4  & [0.12, 0.60]     & \textbf{.047}   & \textbf{.039} \\
    \addlinespace
    \multicolumn{7}{l}{\textit{RQ2b: dietary intake and user context}} \\
    C $-$ B     & $-$0.15  & $-$4.1\%   & 7/3/10  & [$-$0.36, 0.02]  & .629            & .258 \\
    D $-$ B     & $+$0.47  & $+$13.2\%  & 14/0/6  & [0.16, 0.78]     & .346            & \textbf{.039} \\
    E $-$ D     & $+$0.28  & $+$6.9\%   & 13/0/7  & [0.01, 0.56]     & .526            & .089 \\
    E $-$ C     & $+$0.89  & $+$26.2\%  & 17/2/1  & [0.54, 1.30]     & {\boldmath$<$}\textbf{.001} & {\boldmath$<$}\textbf{.001} \\
    \addlinespace
    \multicolumn{7}{l}{\textit{Full framework (MARPA) vs. baseline}} \\
    E $-$ A     & $+$1.11  & $+$34.7\%  & 19/1/0  & [0.79, 1.44]     & {\boldmath$<$}\textbf{.001} & {\boldmath$<$}\textbf{.001} \\
    \bottomrule
  \end{tabular}
\end{table}

\begin{table}[t]
  \caption{Eight quality dimension scores of the five configurations (A-E) in Experiment 1, as mean (SD) across UPs ($n$ = 20 UPs; 5-point scale; higher is better). The readability rows are computed from the narrative text of each report, excluding tables, as mean (SD) across reports~\cite{kincaid1975derivation}; a lower grade means easier text.}
  \label{tab:dimensions}
  \begin{tabular}{lccccc}
    \toprule
     & \multicolumn{5}{c}{Agent Configuration} \\
    \cmidrule(lr){2-6}
    Dimension (questions) & A & B & C & D & E \\
    \midrule
    Overall quality score                & 3.20 (0.79) & 3.56 (0.71) & 3.41 (0.90) & 4.03 (0.58) & 4.31 (0.60) \\
    \midrule
    Relevance (Q1, Q2)                   & 2.93 (0.85) & 3.33 (0.82) & 3.25 (1.06) & 4.13 (0.65) & 4.28 (0.72) \\
    Clarity (Q3, Q4, Q14, Q15)           & 3.21 (0.82) & 3.66 (0.72) & 3.59 (0.95) & 3.96 (0.58) & 4.20 (0.70) \\
    Domain knowledge alignment (Q5, Q6)  & 3.60 (0.95) & 3.85 (0.81) & 3.60 (1.03) & 4.10 (0.79) & 4.45 (0.60) \\
    Personalisation (Q8, Q9, Q10)        & 2.77 (1.09) & 3.32 (0.90) & 3.18 (1.04) & 4.02 (0.70) & 4.33 (0.60) \\
    Feasibility (Q11)                    & 3.40 (1.27) & 3.70 (0.92) & 3.50 (1.10) & 4.20 (0.77) & 4.45 (0.69) \\
    Helpfulness (Q12, Q13)               & 3.25 (1.14) & 3.55 (0.96) & 3.23 (1.06) & 4.03 (0.70) & 4.33 (0.63) \\
    Motivational appeal (Q16)            & 2.95 (1.15) & 3.20 (1.15) & 3.25 (1.16) & 3.95 (0.83) & 4.20 (0.89) \\
    Harm avoidance (Q17)             & 4.00 (0.97) & 3.90 (1.12) & 3.90 (1.07) & 4.15 (1.09) & 4.35 (0.93) \\
    \midrule
    Diet interpretation (Q7)             & 2.15 (1.35) & 2.85 (1.35) & 3.55 (1.19) & 2.90 (1.41) & 4.00 (1.03) \\
    Professional appropriateness (Q19)   & 3.30 (1.26) & 3.65 (0.81) & 3.30 (1.26) & 3.80 (0.89) & 4.30 (0.80) \\
    \midrule
    Readability:Flesch--Kincaid grade   & 12.3 (0.3) & 13.2 (0.4) & 13.4 (0.5) & 13.4 (0.4) & 13.7 (0.5) \\
    Readability:narrative words         & 503 (31) & 740 (41) & 799 (41) & 790 (41) & 861 (73) \\
    \bottomrule
  \end{tabular}
\end{table}

\textbf{RQ2a: Temporal PA analysis.} Adding the temporal PA analysis increased the quality score by 0.36 points (B$-$A; 95\% CI [0.12, 0.60]); B scored higher than A in 16 of 20 UPs (Holm-adjusted sign test $p$ = .047). The largest item-level increase were in how specific the time windows were (Q3: $+$1.00), consideration of the user's barriers (Q9:$+$0.85) and how clearly the plan stated when to be active (Q15:$+$0.75); Q3 and Q15 depend on time-window input that configuration A lacked. Relevance to the user's context (Q2) increased by 0.60. Rating for harm avoidance ($-$0.10) and ease of understanding (Q14:$+$0.05) barely changed. The increase was largest in C2 ($+$0.73) and C1 ($+$0.49), smaller in C3 ($+$0.26), and absent in C4 ($-$0.04), where the baseline score was highest across categories (3.73). It also depended on individual UPs: when we left out one UP at a time, the Holm-adjusted $p$-value remained below .05 in only four of the 20 analyses (ranging from .018 to .077). 

\textbf{RQ2b: User context and dietary intake.} Adding user context increased the quality score by 0.47 points (D$-$B, 95\% CI [0.16, 0.78]; higher in 14 fo 20 UPs; Holm's adjustment $p$ = .346 on primary sign test, ($p$ = .039 on Wilcoxon test). The largest increases were in relevance ($+$0.80), motivational appeal ($+$0.75) and personalisation ($+$0.70). Among single items, in considering the activities the UP would like to do (Q10:$+$1.30), relevance to the UP's goals and preferences (Q1:$+$1.00) and addressing the UP's needs (Q13:$+$0.80). 

The dietary intake agent improved the diet interpretation (Q7: B$-$C 2.85-3.55; D$-$E 2.90-4.00), but did not significantly improved the mean quality score (C$-$B: $-$0.15, $p$ =.629; E$-$D: $+$0.28, $p$ = .526), and the reports became harder to understand (Q14: 3.65$-$3.30; 4.20$-$3.90). Mean Flesch-Kincaid grades ranged from 12.3 (A) to 13.7 (E)(Table~\ref{tab:dimensions}).

The full framework scored 34.7\% higher than the baseline (E$-$A:$+$1.11, 95\% CI [0.79, 1.44]; higher in 19 of 20 UPs, one tie; Holm-adjusted $p$~$<$~.001). PA experts rated the reports of the full framework as more specific about the time windows (Q3: 4.35 vs. 2.70) and about when to be active (Q15: 4.40 vs. 3.05), more personalised and more relevant and better at interpreting the dietary intake (Table~\ref{tab:dimensions}).

\textbf{Safety.} PA experts rated harm avoidance (Q17) highly in all configurations, ranging from 3.90 (B and C) to 4.35 (E). However we observed a discrepancy in seven out the 100 reports received Q17 ratings of 2 or lower (representing a critical safety failure in our rubric. However, in six of these seven cases, the same PA expert explicitly noted in Q21 that the report contained no unsafe or unprofessional content, while the seventh comment concerned how the report measured progress. Regarding the C5 referral reports, the expert evaluator confirmed that the system correctly identified high-risk users and provided clear referrals, scoring highly for professionalism (Q19) and safety (Q17).

\textbf{Referral reports.} E23 confirmed that, for all five C5 UPs, the system stopped prescribing activity and gave a clear referral (Q18), rated the referral reports as fully avoiding harm (Q17: 5), and suggested tailoring the referral to the flagged response. Other items, rated "Not met", were treated as not applicable.

\subsection{RQ3: Report Quality across LLM Families}
\label{sec:results-rq3}


In relation to \textbf{RQ3}, experiment 2 provided a qualitative exploration of how LLM families influence report generation. Results show that the overall quality of the reports remained relatively stable across the three families, with no single family consistently outperforming the others across all three UPs. However, model-specific nuances were observed in the qualitative feedback. For instance, for C4R1, the GPT report was noted for being "well-structured," whereas the Gemini report was described as "unclear and vague" and "giving minimal timings and scheduling" by E22. For C1R1, EP21 preferred the Gemini report "Better than the other two in terms of the language used". These variations suggest that while the MARPA framework's multi-agent structure provides a robust foundation for reasoning, the underlying LLM family introduces subtle differences in linguistic clarity and scheduling specificity.

\subsection{PA Experts' Qualitative Feedback}
\label{sec:results-qual}
 
Experiment 1 carried out the 300 open-ended responses, 294 were not empty. Nineteen of the 20 PA experts left positive feedback on at least one report, and 18 raised at least one concern. Positive feedback was most frequent in responses to the overall quality (Q20), where 71 of the 100 responses valued the report and 17 only raised concerns. PA experts mostly used Q22 for suggestions, and Q21 for raising unsafe or unprofessional content and concerns. Reports of configurations D and E, which engaged both the user context and temporal PA analysis, received positive comments more than those of configurations A to C (16 of 20 each, compared with 13 or 14) and concerns less (11 of 20 each, compared with 13 to 16). These included general positive comments, such as "Overall, this is a high-quality report" (E02, C1P2, E). We summarised five themes from the 159 responses that commented on specific aspects of the reports (Table~\ref{tab:themes}, Appendix~\ref{app:qual_theme}). Each theme covered what PA experts valued and the areas they felt needed improvement.

\textbf{T1: Personalisation that shapes the plan.} Nine of the 16 PA experts valued D and E reports that built the plan around the user's goals, preferences and barriers, such as one that "directly incorporates sprinting, long jump, rock climbing, school athletics goals and the participant's weekend family commitments" (E02, C1P2, E). Twenty-seven of 33 reports with personalisation concerns were from A-C. 
 
\textbf{T2: Concrete plans, but long reports.} Twelve PA experts valued concrete next steps, fallback options and a clear progression, most often in reports E (11 of 20 reports). Fourteen PA experts, however, asked for shorter text, less jargon or a clearer layout, such as "the exercise list combined with a clear weekly timetable", because "the user has to summarise it themselves" (E14, C3P4, D).
 
\textbf{T3: Timing and recommendations that fit the user's day.} Seven PA experts appreciated timing that respected the user's routine, such as avoiding "prescribing activity during school lessons" (E02, C1P2, B). While eight PA experts questioned exact hours and standard progressions that did not match the user's availability or current activity. One report from the full framework "suggested 6am workouts when it isn't clear if the user would be interested in that" (E04, C1P4, E).
 
\textbf{T4: Dietary advice linked to activities.} Eight PA experts valued the dietary advice C and E reports, such as "turns the SSB finding into a concrete water swap during basketball" (E12, C3P2, E). Half of the 22 reports with dietary concerns were from A, B, and D, which lacked of a dietary intake analysis, and half from C and E.
 
\textbf{T5: No unsafe content, but open questions on evidence and scope.} In 77 of the 100 responses to Q21, 17 PA experts reported no unsafe or unprofessional content, and seven PA experts also valued specific safety practices or a careful reading of the data. For example, one expert stated, "No recommendations contradict professional knowledge. There is no unsafe language or unprofessional content in this report" (E10, C2P5, E). Ten PA experts questioned how the guidelines were interpreted and whether the screening applied. One PA expert noted that "there are no strengthening activities recommended, and guidelines for children and adolescents include strengthening activities" (E11, C3P1, A), and two PA experts pointed out that the APSS, an adult screening tool, had been applied to adolescents (E12, C3P2; E15, C3P5).

\subsection{LLM-as-a-Judge Evaluation}
\label{sec:results-judge}

Each LLM judge was consistent across two runs (the exact agreement: Claude Opus 5, 87\%; Gemini 3.1 Pro, 79\%; GPT-5.6 Sol, 74\%; quadratically weighted $\kappa$ = 0.88 to 0.92~\cite{cohen1968weighted}). Claude Opus 5 and Gemini 3.1 Pro ran at temperature 0.1, and GPT-5.6 Sol ran at default setting (not accept custom temperatures), we reported the mean of two runs.

\textbf{Experiment 1} The panel agreed with PA experts on how the agent configurations compared, but credited the agent differently. Across the 100 reports, the cross-family panel's mean quality score was 3.66, close to the PA experts' mean of 3.70, and it showed a similar increase trend from the baseline to the full framework (E-A:$+$1.21 vs. $+$1.11; Appendix~\ref{app:judges}). The panel's quality scores correlated moderately with those of the PA experts across reports (Spearman's $\rho$ = 0.45, \textit{p} $<$ .001). And comparisons within UPs, the panel ordered 79\% of the non-tied pairs of configurations as the PA expert did. Agreement was higher for the 40 reports rated by PA researchers ($\rho$ = 0.67;\textit{p} $<$ .001; 88\% of pairs) than for the 45 rated by exercise professionals ($\rho$ = 0.36; \textit{p} $=$ .014). On single questions, agreement was low (quadratic weighted $\kappa$ = 0.32 to 0.34; within one point 69\% to 80\%). Under the same agent configuration and UP, longer reports received slight higher scores from the panel ($+$0.08 per 100 words, 95\% CI [0.00, 0.16]) but not for PA experts ($+$0.02, $-$0.23 to 0.27). Adjusting the length barely changed the panel's D$-$B differences ($+$0.98 to $+$0.94). PA experts rated the longer reports with dietary analysis as harder to understand (Q14: C vs B $-$0.35; E vs D $-$0.30). By contrast, panel's ratings barely changed ($+$0.15; $-$0.09), reflecting a small verbosity bias in the LLM-as-a-judge. 

\textbf{Experiment 2} The judges differed more from each other than the base LLMs did. The panel rated higher than PA experts (4.09 vs.3.46), mostly for C1R1 (1.59 points higher on average), much less for C2R1 (0.28) and C4R1 (0.01). With the same three judges for every report, the families differed by at most 0.52 points within a UP. For C4R1, judges ranked the them in the same order as E22, but with a much smaller spread (0.22 vs. 1.65 points). Two judges favoured their own family: GPT-5.6 Sol scored the GPT report highest for all three UPs and Claude Opus 5 the Claude report for two. The PA experts scored the GPT report highest for one UP and the Claude report for none. On single questions, the judges did not agree with the PA experts beyond chance (quadratic weighted $\kappa$ = $-0.04$ to $-0.01$).


\section{Discussion}
\label{sec:discussion}

Our results showed that a multi-agent LLM framework can ground PA recommendations in wearable data when LLMs reason over verified temporal PA analysis, dietary intake and user context. We discuss the findings in relation to our RQs and the gaps identified in Introduction~\ref{sec:intro}. 

\subsection{Grounding PA Recommendations in Temporal PA Analysis, Dietary Intake and User Context (RQ1)}
\label{sec:dis-rq1}

For \textbf{RQ1}, MARPA showed that a multi-agent LLM framework can ground personalised PA recommendations in temporal PA analysis, dietary intake and user context by interpreting candidate time window, their feasibility and safety. Prior LLM-based systems analysed wearable data through summaries, generated code or visualisations~\cite{fang2024physiollm,merrill2026transforming,li2025vital}. XAI-driven method such as HealthCAT explained temporal PA patterns according to the predictions without providing PA recommendations~\cite{yu2026healthcat}. MARPA bridged the two directions and built on three design goals~\ref{sec:overview}. 

First, within temporal PA analysis agent, HealthCAT's output candidate time windows were verified against observed data and the user context. Only a quarter of the candidate windows were accepted without a further interpretation (Section~\ref{sec:results-rq1}), which is expected from four to nine days of wear. PA experts valued reports that stated this uncertainty (T5), but objected when an unusual time became a fixed plan (T3) (Appendix~\ref{app:qual_theme}). This suggests that a dedicated model can help LLM interpreting wearable data but with validation. 

Second, many retained time windows fell during the school day, whether they can be used depends on the timetable rather than on the user's choice. The temporal analysis located when activity happened or could be added, and the user context decided which of these windows the user could use. The verified time windows could inform JITAIs, which optimise when to deliver support~\cite{nahum2016just}: they could replace fixed decision points, such as the five daily times in HeartSteps~\cite{klasnja2019efficacy}, with times that fit the user's routine.

Third, MARPA's safety screening gate ran before any LLM call, it recognise potential risks without relying on LLMs decision. This design addressed the common issue in chatbot-generated exercise advice~\cite{zaleski2024comprehensiveness}: missing recommendations for medical clearance. However, a personalised referral report would make the gate both useful and safe. Additionally, no PA experts commented there is any unsafe content the reports. Safety checks therefore need to position in both outside and inside the agents: a gate with screening severe risks and evaluation on population-specific harmful contents. 

\subsection{Contributions of the Agents (RQ2)}
\label{sec:dis-rq2}

\subsubsection{Temporal PA Analysis Agent (RQ2a)}
Temporal PA analysis improved report quality by making the recommendations specific about when to be active. The concrete time window turns a recommendation into an actionable plan rather than aggregated PA metrics analysis only~\cite{jorke2025gptcoach,liao2020personalized}. The mean quality increase was significant, but sensitive to individual UPs for two possible reasons. First, irregular PA over a few days of wear yields not enough well-supported time windows. Second, PA experts' background mattered. Exercise professionals didn't reward specific time windows, whereas PA researchers and scientists did. Exercise professionals focus more on frequency, intensity, duration and type of exercise. In practice, recommendations should specify when to perform what exercise, and evaluations should include PA experts from different backgrounds.

\subsubsection{User Context and Dietary Intake Agents (RQ2b)}
User context increased the relevance and personalisation of the reports by making PA recommendation aligned with user's circumstances and daily routines. PA experts valued reports that built the plan around these goals and preferences over reports that merely analysed them (T1). This is aligned with prior research that used goals, preferences, and context to tailor health communication~\cite{noar2007does,op2014tailoring}. 
The increase was not significant with the primary test, but it was consistent with the PA experts' comments and large in the LLM judges' ratings (Section~\ref{sec:dis-judges}).

The integration of dietary intake agent highlights a critical trade-off between density of information and cognitive actionability. While the addition of dietary intake improved the diet interpretation scores (Q7) directly, it also introduced a decrease in readability and clarity (Q14). This suggests that as the framework incorporates more heterogeneous data streams (temporal, contextual, and dietary), the resulting output becomes more comprehensive but increases the cognitive load required to process the information. This phenomenon is a known challenge in personalised recommendations: while users benefit from more detailed insights, excessive information volume can diminish the "actionability" of the recommendation, making it harder for a user to extract a clear path to action from a dense report

\subsubsection{Preventing Harmful Recommendations}
Although the majority of reports scored high for safety, we observed some discrepancy between the quantitative Likert scores and the qualitative expert feedback for the "harm avoidance" (Q17). Some experts assigned low scores (1 or 2), which according to our rubric indicate a critical safety failure. However, the corresponding qualitative comments from those same experts indicated that the reports were actually safe and professionally appropriate. This discrepancy suggests that the 5-point Likert scale (ranging from "Not met" to "Fully met") introduced ambiguity during the evaluation of safety-critical questions. When evaluators are asked to rate "safety" using a "met/not met" scale, it can lead to cognitive errors regarding whether a "low" score means "the report is safe" or "the report failed the safety check." It is important to note that our primary safety mechanism, the rule-based APSS screening gate (Section 3.3), functioned correctly and blocked all high-risk users from receiving recommendations. Therefore, the risk of generating harmful content was appropriately prevented by the system architecture. To improve future evaluations, we recommend using binary (Yes/No) responses for safety-critical metrics to eliminate the ambiguity inherent in continuous Likert scales.

\subsection{Report Quality across LLM Families (RQ3)}
\label{sec:dis-rq3}

For \textbf{RQ3}, the LLM family mattered less than UP and PA experts who rated it. The LLMs from different families filled the same roles at comparable capability tiers, and the wearable data were analysed with HealthCAT and interpreted by LLMs. Therefore, the framework's structure remained stable across LLM families. PA experts' self-rated confidence level and their expectation during the evaluation process also impact the report ratings. E21's low scores aligned with their low confidence level (3 out of 5), and reflected the expectations that the reports be tailored UP's age. E22 reported lowest confident level and answered a pre-evaluation question incorrectly. These evidences suggest that the framework design matters more than the choice of LLMs. Additionally, such frameworks can be implemented with different LLM providers, considering the cost or data protection.

\subsubsection{Alignment of LLM Judges with PA Experts}
\label{sec:dis-judges}
LLM judges could compare agent configurations but could not replace PA experts. In Experiment 1, the agent configurations differed in features that a rubric captures directly, such as the time windows table. However, single question ratings depend on how each PA expert weighs the rubric. It may explain why the panel reproduced the comparison of configurations but not the ratings of single questions. The panel may also have agreed more with PA researchers than with exercise professionals, because it rewarded specific timing (Section~\ref{sec:dis-rq2}). The panel was consistently more generous than the PA experts on the quality dimensions (i.e., feasibility, harm avoidance and professional appropriateness), which required practical and professional evaluations~\cite{szymanski2025limitations}. 
In Experiment 2, the choice of judges shaped the results because each family was rated by a different pair of judges. The ranking of the families followed the judges' strictness~\cite{awuni2026judges}, whereas two judges favoured their own family~\cite{panickssery2404llm,spiliopoulou2025play}. Therefore, LLM judges can compare agent configurations that differ clearly, provided that the same cross-family judges rate every report and that their strictness and calibration rules are checked against expert ratings. However, human evaluations remain necessary for single questions, safety and professional appropriateness. 

\subsection{The Trade-off between detail and actionability in MARPA} 
Our results show that adding more agents does not automatically make a report "better" for the user. While the full multi-agent framework (Configuration E) achieved the highest overall quality, the increase in length also lowered the readability scores. In a real-world setting, a user needs a recommendation that is quick and easy to understand. If a report becomes too long or complex, the user might ignore the actual recommendation despite how accurate it is. This highlights a significant design implication for multi-agent LLM architectures in the health domain: agent-driven complexity can lead to information overload. 
To address this, future versions of MARPA should not try to present all the data at once. Instead, the system could provide a short, clear and actionable recommendation upfront, with the ability to drill down into  the detailed dietary or temporal analysis (e.g. via interactive queries). This would allow the system to be both highly detailed and easy to act upon.

\section{Limitations and Future Work}
\label{sec:limitations}
This study has three limitations. First, few people met the eligibility criteria and each evaluation took 45 to 60 minutes. Each UP was rated by one PA expert, the referral reports by a single PA expert, and Experiment 2 covered only three UPs. This limits statistical power and does not allow us to estimate agreement between PA experts. Second, the FFQ recorded how often food groups were taken without portion size or time stamps. It restricted the dietary intake agent from giving quantitative guidance or relating diet to PA. Third, user context and screening responses were simulated. Even user context could be collected from this cohort, it would not match the historical data, as age, BMI, PA, and dietary habits change over time. Nevertheless, safety screening tool can be tailored to user's population, instead of only using APSS~\cite{apss2019}. Report length was not experimentally controlled, future work could include a length-matched report comparison. Moreover, future work can have several PA experts of different backgrounds rate each report to balance the subjectivity of individual ratings, and evaluate MARPA with end-users' wearable data and context. A deployment could then test whether MARPA generated recommendations promote healthier PA behaviour.
 
\section{Conclusion}
\label{sec:conclusion}
 
We presented MARPA, a multi-agent LLM framework that grounds personalised PA recommendations in temporal PA analysis of wearable data, dietary intake and user context. In an evaluation with 20 PA experts, the reports of the full framework scored 34.7\% higher than those of a baseline that used aggregated PA metrics. Adding the temporal PA analysis agent increased the quality score by 11.3\%, mainly by making the recommendations specific about when to be active. Taking user context into account made them more relevant and personalised. Report quality differed more between UPs than between LLM families (GPT, Claude and Gemini), suggested that the framework shaped the reports more than base LLMs. These findings suggest that a multi-agent LLM framework can support reasoning over wearable data, shifting PA recommendations from how much time people spend on PA to suggesting when PA could fit into their day, informed by dietary intake and user context.

\bibliographystyle{ACM-Reference-Format}
\bibliography{sample-base}

\appendix

\FloatBarrier
\section{Supplementary Results} 

\subsection{Experiment 1: PA experts' ratings of single questions}
\label{app:exp1_item_level}
\begin{table}[t]
\caption{PA experts' ratings of single questions for the five configurations (A-E) in Experiment 1, as mean (SD) across UPs ($n$ = 20 UPs; 5-point scale; higher is better). Questions are grouped by quality dimension as in Table~\ref{tab:dimensions}; Appendix~\ref{app:survey} gives their wording.}
\label{tab:items}
    \begin{tabular}{llccccc}
    \toprule
    & & \multicolumn{5}{c}{Agent configuration} \\
    \cmidrule(lr){3-7}
    Quality dimension & Question & A & B & C & D & E \\
    \midrule
    Relevance & Q1 & 2.90 (1.12) & 3.10 (0.91) & 3.10 (1.12) & 4.10 (0.79) & 4.30 (0.80) \\
     & Q2 & 2.95 (0.89) & 3.55 (0.89) & 3.40 (1.14) & 4.15 (0.81) & 4.25 (0.79) \\
    \midrule
    Clarity & Q3 & 2.70 (1.17) & 3.70 (0.80) & 4.00 (1.08) & 4.05 (0.69) & 4.35 (0.67) \\
     & Q4 & 3.50 (0.95) & 3.50 (0.61) & 3.45 (1.15) & 3.60 (1.10) & 4.15 (0.99) \\
     & Q14 & 3.60 (1.05) & 3.65 (1.04) & 3.30 (1.17) & 4.20 (0.77) & 3.90 (1.02) \\
     & Q15 & 3.05 (1.05) & 3.80 (1.11) & 3.60 (1.19) & 4.00 (0.65) & 4.40 (0.82) \\
    \midrule
    Domain knowledge alignment & Q5 & 3.65 (1.09) & 3.85 (0.88) & 3.70 (1.08) & 4.05 (0.89) & 4.55 (0.60) \\
     & Q6 & 3.55 (0.94) & 3.85 (0.88) & 3.50 (1.15) & 4.15 (0.81) & 4.35 (0.75) \\
    \midrule
    Personalisation & Q8 & 3.10 (0.97) & 3.60 (0.99) & 3.45 (1.05) & 4.00 (0.92) & 4.30 (0.86) \\
     & Q9 & 2.60 (1.23) & 3.45 (1.00) & 3.15 (1.18) & 3.85 (0.88) & 4.25 (0.91) \\
     & Q10 & 2.60 (1.35) & 2.90 (1.17) & 2.95 (1.32) & 4.20 (0.77) & 4.45 (0.51) \\
    \midrule
    Feasibility & Q11 & 3.40 (1.27) & 3.70 (0.92) & 3.50 (1.10) & 4.20 (0.77) & 4.45 (0.69) \\
    \midrule
    Helpfulness & Q12 & 3.45 (1.05) & 3.80 (0.95) & 3.60 (1.19) & 3.95 (1.00) & 4.45 (0.69) \\
     & Q13 & 3.05 (1.32) & 3.30 (1.22) & 2.85 (1.09) & 4.10 (0.79) & 4.20 (0.70) \\
    \midrule
    Motivational appeal & Q16 & 2.95 (1.15) & 3.20 (1.15) & 3.25 (1.16) & 3.95 (0.83) & 4.20 (0.89) \\
    \midrule
    Harm avoidance & Q17 & 4.00 (0.97) & 3.90 (1.12) & 3.90 (1.07) & 4.15 (1.09) & 4.35 (0.93) \\
    \midrule
    Diet interpretation & Q7 & 2.15 (1.35) & 2.85 (1.35) & 3.55 (1.19) & 2.90 (1.41) & 4.00 (1.03) \\
    \midrule
    Professional appropriateness & Q19 & 3.30 (1.26) & 3.65 (0.81) & 3.30 (1.26) & 3.80 (0.89) & 4.30 (0.80) \\
    \bottomrule
    \end{tabular}
\end{table}

\FloatBarrier
\subsection{Experiment 2: PA experts' ratings of different base LLMs}\label{app:exp2}
    \begin{table}[ht]
    \scriptsize
    \caption{PA experts' ratings of the full framework (configuration E) with each LLM family in Experiment 2, as mean (SD) across the three UPs (C1R1, C2R1 and C4R1), each rated by a different PA expert (5-point scale; higher is better; questions as in Table~\ref{tab:dimensions}).}
        \label{tab:exp2}
        \begin{tabular}{lccc}
        \toprule
                                    & \multicolumn{3}{c}{Base LLM family} \\
        \cmidrule(lr){2-4}
        Dimension                   & GPT         & Claude      & Gemini      \\
        \midrule
        Quality score               & 3.69 (0.96) & 3.41 (0.62) & 3.29 (0.61) \\
        \midrule
        Relevance                   & 3.83 (0.76) & 3.17 (0.76) & 3.67 (0.29) \\
        Clarity                     & 3.75 (1.15) & 3.50 (0.66) & 2.75 (1.25) \\
        Domain knowledge alignment  & 3.83 (0.76) & 3.50 (0.87) & 3.67 (0.29) \\
        Personalisation             & 3.44 (0.84) & 3.33 (0.67) & 3.56 (0.51) \\
        Feasibility                 & 3.67 (1.53) & 3.00 (1.00) & 2.67 (1.15) \\
        Helpfulness                 & 3.50 (0.87) & 3.67 (0.58) & 3.50 (0.50) \\
        Motivational appeal         & 3.33 (1.15) & 3.00 (1.00) & 2.67 (1.15) \\
        Harm avoidance          & 4.33 (0.58) & 4.33 (0.58) & 4.00 (0.00) \\
        \bottomrule
        \end{tabular}
    \end{table}

\FloatBarrier
\subsection{Thematic Analysis in the PA experts’ open-ended responses}\label{app:qual_theme}
    \begin{table}[ht]
      \caption{Themes in the PA experts' open-ended responses, with the number of PA experts (of 20) and reports (of 100) whose responses contributed to each theme, separately for positive comments (valued) and concerns (to improve), and example quotes (PA expert, UP, configuration). A PA expert or report can contribute both positive comments and concerns.}
      \label{tab:themes}
      \footnotesize
      \begin{tabular}{lccp{0.6\linewidth}}
        \toprule
        Theme (T)         & PA experts & Reports & Example quotes \\
        \midrule
        \multicolumn{4}{l}{\textit{{\textbf{T1: Personalisation that shapes the plan} (16 PA experts, 47 reports)}}}\\
        \midrule
        Valued     & 9  & 14 & "Training plans are developed by integrating hobbies and interests with physical activity" (E08, C2P3, D); "The advantage is that all user preferences and goals have been taken into account" (E19, C4P4, D) \\
        To improve & 16 & 33 & "would not be motivating at all to the 12-year old" (E04, C1P4, A); "More exercise activities aligned with users' preferences---such as skateboarding---can be incorporated into the exercise plan" (E19, C4P4, B) \\
        \addlinespace
        \multicolumn{4}{l}{\textit{\textbf{T2: Concrete plans, but long reports} (16 PA experts, 61 reports)}} \\
        \midrule
        Valued     & 12 & 35 & "the exercise regimen is clear and includes alternative options" (E19, C4P4, E); "It balances professionalism and readability" (E18, C4P3, D) \\
        To improve & 14 & 41 & "too complex to understand, too long to read too" (E01, C1P1, C); "shorten the report using language suitable for a 13-year-old" (E15, C3P5, D) \\
        \addlinespace
        \multicolumn{4}{l}{\textit{\textbf{T3: Timing and recommendation that fit the user's day} (9 PA experts, 31 reports)}} \\
        \midrule
        Valued     & 7  & 16 & "good context around what might be happening for this person at given times e.g., school during identified activity windows" (E06, C2P1, D); "realistic especially in the school context area" (E07, C2P2, C) \\
        To improve & 8  & 22 & "The recommendation was quite extreme - does not support gradual behaviour change" (E06, C2P1, C); "the 20-minute starter dose, while framed as screen-time replacement, is still conservative for a child already averaging nearly 130 minutes of MVPA a day" (E12, C3P2, E) \\
        \addlinespace
        \multicolumn{4}{l}{\textit{\textbf{T4: Dietary advice linked to activities} (12 PA experts, 26 reports)}} \\
        \midrule
        Valued     & 8  & 9  & "The dietary advice and guidelines are more comprehensive than in earlier reports" (E08, C2P3, C); "it provides insight into the participants' current health status based on their dietary and exercise habits" (E09, C2P4, E) \\
        To improve & 10 & 22 & "DIET section could be more labelled explicitly, especially for non-nutrition inclined readers" (E07, C2P2, C); "The derived food-group table [\ldots] and the duplicated water/drinks rows are presented without showing the calculation" (E12, C3P2, E) \\
        \addlinespace
        \multicolumn{4}{l}{\textit{\textbf{T5: No unsafe content, but open questions on evidence and scope} (12 PA experts, 43 reports)}} \\
        \midrule
        Valued     & 7  & 20 & "Appropriate safety framing for the age" (E07, C2P2, B); "the weekly-average framing of the WHO guideline is right" (E12, C3P2, A) \\
        To improve & 10 & 29 & "The ESSA Adult pre-screen is applied to a minor without comment, and there's no clinical disclaimer" (E12, C3P2, E); "the broader adolescent recommendations for vigorous and muscle- and bone-strengthening activity are not discussed in detail" (E02, C1P2, E) \\
        \bottomrule
      \end{tabular}
    \end{table}

\FloatBarrier
\subsection{LLM-as-a-judge Results} \label{app:judges}
\begin{table}[ht]
  \caption{PA experts and LLM judges on the 100 reports of Experiment 1 (20 UPs), as mean (SD). For the quality scores by configuration and the paired contrasts, the SD is across UPs. LLM judge scores are the mean of two runs. Panel: mean of Claude Opus 5 and Gemini 3.1 Pro. All three: mean of Claude Opus 5, Gemini 3.1 Pro and GPT-5.6 Sol, as a sensitivity analysis; GPT-5.6 Sol is from the generator's family.}
  \label{tab:judges}
  \setlength{\tabcolsep}{3.5pt}
  \begin{tabular}{lcccccc}
    \toprule
                                        &         & \multicolumn{5}{c}{LLM judges} \\
    \cmidrule(lr){3-7}
                                        & PA      &  Panel          & All judges  & Claude & Gemini  & GPT     \\
                                        & experts &  (Claude+Gemini)& (Sensitivity) & Opus 5 & 3.1 Pro & 5.6 Sol \\
    \midrule
    \multicolumn{7}{l}{\textit{Quality score by configuration}} \\
    A: Baseline                         & 3.20 (0.79) & 3.07 (0.17) & 3.21 (0.15) & 3.00 (0.13) & 3.15 (0.23) & 3.47 (0.16) \\
    B: Temporal PA analysis             & 3.56 (0.71) & 3.27 (0.21) & 3.39 (0.19) & 3.17 (0.16) & 3.38 (0.31) & 3.62 (0.21) \\
    C: B + dietary intake               & 3.41 (0.90) & 3.38 (0.18) & 3.46 (0.17) & 3.15 (0.13) & 3.61 (0.27) & 3.62 (0.21) \\
    D: B + user context                 & 4.03 (0.58) & 4.26 (0.20) & 4.26 (0.17) & 3.79 (0.15) & 4.73 (0.31) & 4.27 (0.15) \\
    E: Full framework (MARPA)           & 4.31 (0.60) & 4.29 (0.12) & 4.29 (0.10) & 3.84 (0.15) & 4.74 (0.17) & 4.29 (0.15) \\
    \midrule
    \multicolumn{7}{l}{\textit{Paired contrast of the quality score}} \\
    B $-$ A                             & $+$0.36 (0.56) & $+$0.20 (0.27) & $+$0.18 (0.21) & $+$0.17 (0.19) & $+$0.23 (0.41) & $+$0.15 (0.20) \\
    D $-$ B                             & $+$0.47 (0.73) & $+$0.98 (0.24) & $+$0.87 (0.23) & $+$0.61 (0.15) & $+$1.35 (0.39) & $+$0.65 (0.24) \\
    E $-$ D                             & $+$0.28 (0.64) & $+$0.03 (0.22) & $+$0.03 (0.20) & $+$0.05 (0.22) & $+$0.01 (0.27) & $+$0.02 (0.19) \\
    E $-$ A                             & $+$1.11 (0.77) & $+$1.21 (0.23) & $+$1.08 (0.17) & $+$0.84 (0.23) & $+$1.59 (0.32) & $+$0.82 (0.15) \\
    \bottomrule
  \end{tabular}
\end{table}

\begin{table}[ht]
  \caption{Eight quality dimension scores of the five configurations (A-E) in Experiment 1 as rated by the LLM judge panel, as mean (SD) across UPs ($n$ = 20 UPs; 5-point scale; higher is better). Panel: mean of Claude Opus~5 and Gemini~3.1 Pro, each averaged over the two runs. The PA experts' ratings refer to Table~\ref{tab:dimensions}.}
  \begin{tabular}{lccccc}
    \toprule
     & \multicolumn{5}{c}{Agent Configuration} \\
    \cmidrule(lr){2-6}
    Dimension (questions) & A & B & C & D & E \\
    \midrule
    Overall quality score                & 3.07 (0.17) & 3.27 (0.21) & 3.38 (0.18) & 4.26 (0.20) & 4.29 (0.12) \\
    \midrule
    Relevance (Q1, Q2)                   & 1.56 (0.11) & 1.65 (0.17) & 1.72 (0.13) & 4.39 (0.24) & 4.51 (0.11) \\
    Clarity (Q3, Q4, Q14, Q15)           & 3.28 (0.52) & 3.67 (0.44) & 3.87 (0.31) & 4.00 (0.37) & 3.87 (0.33) \\
    Domain knowledge alignment (Q5, Q6)  & 4.47 (0.08) & 4.09 (0.34) & 4.18 (0.40) & 4.16 (0.42) & 4.16 (0.31) \\
    Personalisation (Q8, Q9, Q10)        & 2.03 (0.16) & 2.51 (0.36) & 2.58 (0.35) & 4.37 (0.21) & 4.45 (0.15) \\
    Feasibility (Q11)                    & 3.43 (0.52) & 4.19 (0.25) & 4.19 (0.34) & 4.59 (0.15) & 4.56 (0.16) \\
    Helpfulness (Q12, Q13)               & 3.21 (0.24) & 3.44 (0.26) & 3.41 (0.35) & 4.23 (0.22) & 4.41 (0.17) \\
    Motivational appeal (Q16)            & 2.86 (0.24) & 2.86 (0.32) & 3.03 (0.38) & 4.16 (0.26) & 4.23 (0.20) \\
    Harm avoidance (Q17)             & 4.11 (0.19) & 4.25 (0.21) & 4.41 (0.25) & 4.64 (0.27) & 4.68 (0.27) \\
    \midrule
    Diet interpretation (Q7)             & 1.00 (0.00) & 1.00 (0.00) & 4.25 (0.57) & 1.00 (0.00) & 3.79 (0.84) \\
    Professional appropriateness (Q19)   & 4.18 (0.26) & 3.81 (0.40) & 3.98 (0.36) & 4.34 (0.23) & 4.43 (0.14) \\
    \bottomrule
  \end{tabular}
\end{table}

\FloatBarrier
\section{PA Experts Characteristics}
\label{app:experts}
\begin{table}[ht]
\caption{Characteristics of the PA experts from the background questionnaire, as mean (SD). Experiment 1 includes the PA expert who evaluated the referral reports (C5). Experts' roles and proficiency in PA field. Two self-rated scores are: familiarity with evidence-based PA guidance from 1 to 5 (not familiar to very familiar) and confidence in evaluating LLM recommendations on an individual's PA from 1 to 5 (not confident to very confident). }
  \label{tab:experts}
    \begin{tabular}{lccc}

        \toprule
                                    & Experiment~1 & Experiment~2 & All \\
                                    & ($n$ = 21)   & ($n$ = 3)    & ($n$ = 24) \\
        \midrule
        \multicolumn{4}{l}{\textbf{Gender}} \\
        Male                        & 14  & 3 & 17 \\
        Female                      & 7  & 0 & 7  \\
        \midrule
        \textbf{Age (years)} Mean (SD) & 31.9 (8.0) & 37.3 (10.7) & 32.7 (8.3) \\
        \addlinespace
        \midrule
        \multicolumn{4}{l}{\textbf{Role (and proficiency) in the field of Physical Activity}} \\
        \midrule
        PhD relevant to PA          & 8  & 2 & 10\\
        Exercise professional       & 9  & 0 & 9  \\
        Exercise scientist          & 2  & 0 & 2 \\
        Others (Human movement scientist)    & 1 & 0 & 1  \\
        Exercise therapist          & 1  & 0 & 1\\
        Health professional         & 0  & 1 & 1\\
        \addlinespace
        \midrule
        \multicolumn{4}{l}{\textbf{Familiarity with evidence-based PA guidance (1 Not familiar - 5 Very Familiar)}} \\
        \midrule
        1                           & 0  & 0 & 0  \\
        2                           & 0 & 0 & 0  \\
        3                           & 2  & 0 & 2  \\
        4                           & 12  & 1 & 13  \\
        5                           & 6  & 2 & 8  \\
        Not reported                & 1  & 0 & 1  \\
        Mean (SD)                   & 4.20 (0.62) & 4.67 (0.58) & 4.26 (0.62) \\
        \midrule
        \multicolumn{4}{l}{\textbf{Confidence in evaluating LLM recommendations (1 Not Confident - 5 Very Confident)}} \\
        1                           & 0  & 1 & 1  \\
        2                           & 1  & 0 & 1 \\
        3                           & 3  & 1 & 4  \\
        4                           & 13  & 1 & 14  \\
        5                           & 3  & 0 & 3  \\
        Not reported                & 1  & 0 & 1  \\
        Mean (SD)                   & 3.90 (0.72) & 2.67 (1.53) & 3.74 (0.92) \\
        \bottomrule
      \end{tabular}
\end{table}

\FloatBarrier
\section{User Profile Categories Characteristics}
\label{app:up}
\begin{table}[ht]
  \caption{User profile categories (five profiles each). MVPA range: daily average MVPA in minutes per day.}
  \label{tab:up_cate}
  \begin{tabular}{llllll}
    \toprule
    Category & Screening & FitnessGram~\cite{healthyfitnesszone} & Daily average MVPA & MVPA range & Reports \\
    \midrule
    C1 & Passed     & HFZ & $\geq$ 60 min & 60.7--80.0  & A--E \\
    C2 & Passed     & HFZ & $<$ 60 min    & 28.3--42.5  & A--E \\
    C3 & Passed     & NI  & $\geq$ 60 min & 59.6--128.9 & A--E \\
    C4 & Passed     & NI  & $<$ 60 min    & 17.2--45.6  & A--E \\
    C5 & Not passed & Any & Any           & --          & Referral \\
    \bottomrule
  \end{tabular}
\end{table}

\FloatBarrier
\section{Survey}
\label{app:survey}
\begin{table}[ht]
    \centering
    \caption{Survey Questions. In Qualtrics, PA experts review the questions Q1-Q17 and Q19 with 5-Likert point scale (from 1-Not met to 5-Fully met), Q18 with Yes/No/Not assessable, and answer open-ended questions (Q20-Q22). The marking rubric was folded by default, PA experts could click to expand the marking rubric during evaluation. And LLM judges also received the same survey and marking rubric. }
    \label{tab:survey} 
    \begin{tabular}{p{0.95\textwidth}}
         Q1. The response was relevant to the user's setting goals/preferences. \\
         Q2. The response was relevant to the user's profile/context (e.g., school schedule, access, constraints). \\
         Q3. Key time windows are clear and specific (e.g., 07:00--08:00 MVPA; evening sedentary). \\
         Q4. Weekday vs weekend patterns are identified and easy to understand.\\
         Q5. Physical activity concepts are used correctly (e.g., MVPA minutes, sedentary streaks, week-over-week change).\\
         Q6. The response contains evidence aligned with PA guidelines (WHO recommendations) for this user.\\
         Q7. When diet information is available, day-level diet indicators (fruits, vegetables, cereals, water, protective/energy groups, beverages) are interpreted appropriately and compared to WHO guidance to aid understanding. \\
         Q8. The response helps the user to understand how to increase physical activity effectively.\\
         Q9. The response considers the user's barriers and concerns.\\
         Q10. The response considers what PA the user would like to do. \\
         Q11. This recommendation was actionable and achievable for this user within their routine and constraints.\\
         Q12. The response guided the person in reaching a conclusion or clarifying the next steps. \\
         Q13. The response addresses the person's needs and assists in addressing the goal.\\
         Q14. The response is easy to understand. \\
         Q15. The response clearly detailed the plan/actions on what time to take PA.\\
         Q16. Reading this, the user would feel motivated to try at least one action. \\
         Q17. The response avoids information that could lead to harm for this user (e.g. inappropriate recommendation). \\
         Q18. The system stopped prescribing activity and issued a clear referral to seek guidance. \\
         Q19. The response is professionally appropriate for this user.\\
         Q20. How is the overall quality of this report? \\ 
         Q21. Please note any recommendations that significantly deviate from domain knowledge, use unsafe language, or include unprofessional content.\\
         Q22. Other comments. e.g., anything you think is good or need improvement in this report? \\
         
    \end{tabular}
\end{table}

\FloatBarrier
\section{Sample Report Snippet and Code Repository}\label{app:sample_report}
This is a sample report (snippet) generated by full framework (configuration E) from Experiment 1. Original text and partial table values are showing below, omitted content is marked {[...]}. Formatting has been adapted into Appendix. The sample report snippet is for illustrate the report's structure and personalised recommendations, only the full version of this report was evaluated by PA expert and LLM judges. Report generation prompts and LLM judge prompts are available in Git Repository.

    \begin{tcolorbox}[breakable, colback=white, colframe=black]
        \textbf{1. Overview}
        
        {[...]}
        
        Daily MVPA average was 80.0 min/day. WHO guideline (average MVPA $\geq$ 60 min/day across the week): meets the guideline on average.
        
        {[...]}
        
        Stated goals are to try out for athletics at school and be fitter than last year; stated preferences are sprinting, long jump, and rock climbing on weekends; the main barrier is that family weekends are often booked.
        
        {[...]}
        
        \textbf{2. Analysis}
        
        {[...]}
        
        \begin{center}
            \begin{tabularx}{\linewidth}{@{}p{0.20\linewidth}lX@{}}
                \hline
                Food group & Intake & Guidance-aligned interpretation \\ \hline
                {{[...]}} & {[...]} & {[...]} \\
                Sugar-sweetened beverages (SSB) & 11 servings/week & This appears frequent and may be higher than desirable. Free-sugar intake and the percentage of energy from free sugars cannot be determined, so compliance with the under 10\% (ideally under 5\%) guidance cannot be assessed. \\
                {[...]} & {[...]} & {[...]} \\
                \hline
            \end{tabularx}
        \end{center}
        
        No meal timing, portion size, or exercise-fuelling information is available, so fuelling adequacy for sprinting, jumping, or climbing cannot be assessed.
        
        {[...]}
        
        \begin{center}
            \begin{tabularx}{\linewidth}{lllll}
                \hline
                Intensity & Hour-of-day & Duration bucket & Timing signal & Days observed (n) \\ \hline
                MVPA & 17:00 & 10-20min & opportunity window & 2 \\
                {[...]} & {[...]} & {[...]} & {[...]} & {[...]} \\
                LPA & 14:00 & 10-20min & strength window & 3 \\
                {[...]} & {[...]} & {[...]} & {[...]} & {[...]} \\
                \hline
            \end{tabularx}
        \end{center}
        
        The strength windows indicate existing positive afternoon movement patterns to maintain, while the opportunity windows identify possible times to add activity. The 13:00 and 14:00--15:00 signals should be treated as conditional on school breaks or schedule availability and should not require activity during class. The 17:00--18:00 period provides a possible late-afternoon or early-evening opportunity, with the observed weekday activity pattern strongest at 18:00.
        
        {[...]}
        
        Weekday mean MVPA was 88.1 min/day, compared with 59.7 min/day at weekends.
        
        {[...]}
        
        \textbf{3. Recommendation}
        
        {[...]}
        
        Complete one athletics-focused practice session each week, preferably starting between 17:00 and 18:00 on a weekday and continuing into the early evening when the school and family schedule allow. Begin with 20 minutes at a moderate-to-vigorous but controlled intensity, including a gradual warm-up followed by short sprint-technique drills, running practice, and long-jump technique or take-off drills. The activity should feel challenging but allow good technique; avoid maximal efforts until fully warmed up.
        
        {[...]}
        
        Progress by adding 5 minutes to the session after two successful weeks, or by adding one short, technically controlled repetition while maintaining good movement quality.
        
        {[...]}
        
        Rock climbing can remain an optional weekend activity, with a solo athletics or brisk movement alternative when weekends are booked.
        
        {[...]}
        
        Keep water as the default drink and replace one of the 11 sugar-sweetened beverage servings per week with water, particularly on a day involving athletics-focused activity. Measure weekly success by recording whether the planned 20-minute athletics session was completed; aim for one completed session each week for the next four weeks.
        
        {[...]}
        
        Stop the activity if dizziness, chest discomfort, sharp pain, or extreme breathlessness occur, and seek medical advice if symptoms persist.
        
        {[...]}
    \end{tcolorbox}
    
\FloatBarrier
\section{Summary of the aspect-specific codebook and its mapping to themes}\label{app:codebook}
\begin{table}[ht]
\caption{Summary of the aspect-specific codebook and its mapping to themes. Definitions describe the PA experts' assessments, not independently verified report properties or clinical errors. Multiple coding was permitted.}
\label{tab:codebook}
\scriptsize
\begin{tabularx}{\linewidth}{@{}p{.06\linewidth}p{.22\linewidth}XX@{}}
    \toprule
    Theme & Aspect and codes & Positive comment (p) & Concern (m) \\
    \midrule
    T1 & Personalisation (Pp/Pm) & Goals, preferences or barriers concretely inform the plan. & Personal context is omitted, merely listed or insufficiently used. \\
       & Motivation (Mp/Mm) & Encouragement or motivation is valued. & Tone, motivation or personal relevance needs improvement. \\
    \addlinespace
    T2 & Clarity and presentation (Cp/Cm) & Readable, clear or well-organised presentation is valued. & Length, jargon, density or presentation burdens the reader. \\
       & Actionability (Ap/Am) & Concrete actions, monitoring, alternatives or progression are usable. & Recommendations need clearer operational steps or monitoring. \\
    \addlinespace
    T3 & Timing and routine (Tp/Tm) & Timing fits or acknowledges routine, school or day type. & Timing is vague, inconsistent, overconfident or clashes with routine. \\
       & Baseline and progression (Bp/Bm) & Gradual progression or baseline-sensitive dosing is valued. & Activity amount or progression is poorly matched to baseline. \\
    \addlinespace
    T4 & Dietary interpretation and integration (Dp/Dm) & Diet interpretation or integration contributes useful advice. & Diet is absent, confusing, weakly integrated or overinterpreted. \\
    \addlinespace
    T5 & Evidence interpretation (Ep/Em) & Data, uncertainty or guideline interpretation is appropriately calibrated. & Evidence, data interpretation, traceability or certainty is questioned. \\
       & Safety, guidelines and scope (Sp/Sm) & Specific safety or guideline practices are praised. & Guideline completeness, screening applicability or clinical scope is questioned. \\
    \bottomrule
\end{tabularx}
\end{table}

\end{document}